\PassOptionsToPackage{table}{xcolor} 
\documentclass[10pt,twocolumn,letterpaper]{article}

\usepackage{cvpr}      
\definecolor{oursbg}{RGB}{230,240,250}
\usepackage{soul}

\usepackage{xcolor}
\usepackage{pifont}
\newcommand{\cmark}{\textcolor{green!55!black}{\ding{51}}}
\newcommand{\xmark}{\textcolor{red!80!black}{\ding{55}}}

\usepackage{booktabs}
\usepackage{multirow}
\usepackage{makecell}  
\usepackage{capt-of}
\usepackage{booktabs,tabularx,makecell,amssymb}
\usepackage[table]{xcolor}
\usepackage{tabularx}
\usepackage{array}
\usepackage[table]{xcolor}   
\usepackage{pifont}          
\usepackage{wasysym}         
\usepackage{graphicx}        
\usepackage[utf8]{inputenc}
\usepackage{fontawesome5} 
\definecolor{cvprblue}{rgb}{0.21,0.49,0.74}
\usepackage[pagebackref,breaklinks,colorlinks,allcolors=cvprblue]{hyperref}

\def\confName{CVPR}
\def\confYear{2027}
\definecolor{pqblue}{RGB}{144,213,255}
\newcommand{\datasetstyle}{\textit{\textbf{Phys\textcolor{teal}{Quant}}}\xspace}

\usepackage{xcolor}
\usepackage{soul}
\setulcolor{teal}
\setul{}{0.68pt}
\title{\datasetstyle: A Study of Quantitative Physical Understanding, Control, and Planning in Vision-Language-Action Models}

\author{
Phu Loc Nguyen\textsuperscript{1},
Hao Vo\textsuperscript{1},
Cuong Ngo\textsuperscript{1},
Duy Minh Ho Nguyen\textsuperscript{2,3,4},
Anh Nguyen\textsuperscript{5},
Khoa Vo\textsuperscript{6},
Ngan Le\textsuperscript{1} \\
\textsuperscript{1}AICV Lab, University of Arkansas, USA \quad
\textsuperscript{2}University of Stuttgart, Germany \\
\textsuperscript{3}German Research Center for AI\quad
\textsuperscript{4}Max Planck Research School for Intelligent Systems, Germany\\
\textsuperscript{5}University of Liverpool, UK \\
\textsuperscript{6}University of Tennessee, Knoxville, USA\\[2pt]
{%
\ttfamily\small
\makebox[\linewidth][c]{%
\parbox{0.95\linewidth}{\centering
\href{https://uark-aicv.github.io/PhysQuant/}{\faGlobe\ Project Page}
}}%
}%
}

\usepackage{xcolor}
\usepackage{soul}

\begin{document}
\maketitle
\begin{abstract}
Quantitative physical understanding refers to a model's ability to perceive and reason about measurable properties of the physical world, such as object dimensions, spatial distances, and geometric relationships, in metric units. This capability is essential for robotic manipulation, where agents must ground numerical instructions in physical environments and translate them into precise actions. However, existing Vision-Language-Action (VLA) benchmarks primarily focus on semantic and relative spatial understanding, leaving quantitative manipulation capabilities largely unexplored. We introduce \datasetstyle, a large-scale dataset and benchmark comprising 50K demonstration trajectories across nine task families spanning Spatial Understanding, Spatial Control, and Long-Horizon Planning. Unlike prior benchmarks, \datasetstyle employs an autonomous data collection pipeline under expert design with parametric object generation, controlled domain randomization, and collision-aware motion planning, enabling scalable and diverse quantitative manipulation tasks. Evaluating seven representative VLAs reveals substantial limitations, with the strongest model achieving only 3.6\% overall success. Further analyses show that environmental diversity significantly degrades performance, while explicit 3D spatial and physical information significantly improves task success. These findings highlight the limitations of current VLAs in quantitative physical grounding and provide a foundation for developing more precise and reliable robotic agents.
\end{abstract}    
\begin{figure*}[!t]
    \centering
    \includegraphics[width=\textwidth]{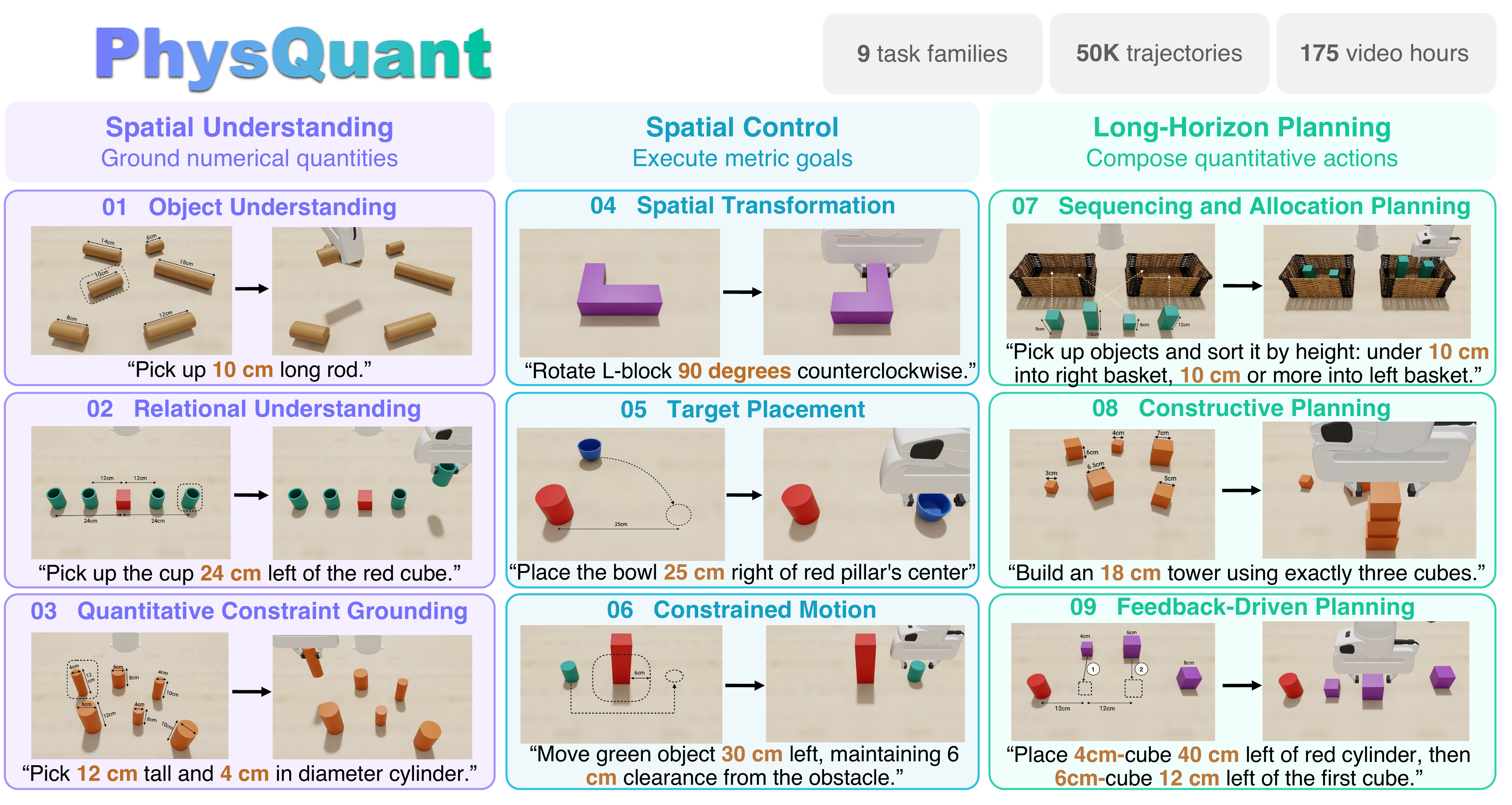}
    \caption{\textbf{Overview of \datasetstyle.} Nine task families span spatial understanding, spatial control, and long-horizon planning. The illustrated instructions require grounding physical and spatial measurements, executing metric goals, and coordinating actions under quantitative constraints.}
    \label{fig:teaser}
\end{figure*}
\section{Introduction}
Recent massive advances in robot learning have given rise to Vision-Language-Action (VLA) models~\cite{bjorck2025gr00t,kim2024openvla,black2024pi_0,intelligence2025pi05,ye2026world,han2026geometric,qu2025spatialvla,zhang2025spatial,yuan2026fast,fang2026molmoact2,li2026spatial}, which build on vision foundation models (VFMs)~\cite{bai2025qwen3,lin2025depth,wan2025wan,achiam2023gpt,comanici2025gemini,touvron2023llama,steiner2024paligemma} show strong promise for dexterous manipulation~\cite{niu2026t,an2025dexterous} and high-stakes applications such as robotic surgery~\cite{nelson2026open,kim2024towards, he2025cosmos, kim2024surgical, sun2026surgvla,haworth2026suturebot}. 
Such tasks demand more than semantic recognition and general instruction following. 
\textcolor{black}{Robots must translate numerical instructions into accurate physical actions. Picking up a 10 cm block requires identifying an object by its dimensions, while moving it by 20 cm requires achieving the specified displacement. Both tasks require quantitative geometric grounding: connecting numerical values and units to scene measurements and using them to guide manipulation.}

\textcolor{black}{How reliably VLA models satisfy these requirements remains an open question. Existing benchmarks evaluate spatial relationships, task transfer, and language-conditioned action sequences \cite{liu2023libero,mees2022calvin,zhang2025vlabench}. 
Building on these efforts, we investigate how VLAs use quantitative requirements across object selection, constrained control, and multi-step manipulation within a common evaluation setting.}

We introduce \datasetstyle, a simulation benchmark comprising nine task families organized into \textit{Spatial Understanding}, \textit{Spatial Control}, and \textit{Long-Horizon Planning}, as illustrated in Figure~\ref{fig:teaser}. The tasks require selecting objects from measurements, satisfying numerical constraints on motion and placement, and combining quantitative goals across successive actions. A parameterized generation pipeline varies object geometry, numerical targets, distractors, and scene configurations to produce approximately 50K demonstrations with structured geometric annotations. Task-specific evaluators assess whether the resulting object states and trajectories satisfy the requested conditions.

We conduct extensive evaluations of seven representative VLA models on \datasetstyle, revealing substantial limitations in quantitative physical manipulation, with the best-performing model achieving only 3.6\% overall success. Geometry-specialized models generally outperform generalist VLAs, suggesting the benefits of incorporating explicit geometric representations. Further diagnostic studies reveal that increasing environmental diversity considerably degrades policy performance, while providing additional spatial and physical information significantly improves task success. These findings highlight persistent challenges in quantitative grounding, precise execution, and generalization across diverse physical environments.

In summary, our contributions are threefold. \textbf{(i)} We introduce \datasetstyle, a large-scale dataset and benchmark comprising nine task families that systematically evaluate quantitative physical understanding, control, and planning in robotic manipulation. \textbf{(ii)} We propose a scalable construction pipeline that generates diverse end-to-end data for efficiently learning quantitative physical understanding. \textbf{(iii)} We design an evaluation framework that connects task success to physical accuracy and diagnostic analyses to reveal the limitations of existing VLAs in quantitative manipulation alongside systematic failure analysis.

\begin{table*}[t]
\centering
\caption{
\textbf{Comparison of robotic manipulation datasets and benchmarks.}
Existing benchmarks primarily focus on general manipulation, relative spatial understanding, or long-horizon task execution, whereas \datasetstyle systematically evaluates quantitative physical understanding and manipulation across three core capabilities: Spatial Understanding, Spatial Control, and Long-Horizon Planning. Unlike prior benchmarks, \datasetstyle explicitly incorporates numerical grounding throughout these capabilities.}
\label{tab:benchmark_comparison}

\setlength{\tabcolsep}{3pt}
\renewcommand{\arraystretch}{1.0}
\small

\resizebox{\textwidth}{!}{%
\begin{tabular}{@{}l c c l l c c c c@{}}
\toprule
\textbf{Benchmark}
& \makecell[l]{\textbf{Categories}}
& \makecell[l]{\textbf{Trajectories}}
& \makecell[l]{\textbf{Collection}}
& \makecell[l]{\textbf{Focus}}
& \makecell{\textbf{Spatial}\\\textbf{Understanding}}
& \makecell{\textbf{Spatial}\\\textbf{Control}}
& \makecell{\textbf{Long-Horizon}\\\textbf{Planning}}
& \makecell{\textbf{Numerical}\\\textbf{Grounding}} \\
\midrule
LIBERO~\cite{liu2023libero}
& 4  & 6.5K & Teleoperation & Relations; task transfer 
& \xmark & \xmark & \xmark & \xmark \\
LIBERO-Plus~\cite{fei25libero-plus}
& 4  & 20K+ & Augmentation & Perturbation robustness 
& \xmark & \xmark & \xmark & \xmark \\
LIBERO-PRO~\cite{zhou2026liberoprorobustfairevaluation}
& 4 & -- & Augmentation & Generalization
& \xmark & \xmark & \xmark & \xmark \\
CALVIN~\cite{calvin}
& -- & -- & Teleoperation & Task sequences
& \xmark & \xmark & \cmark & \xmark \\
RoboTwin 2.0~\cite{robotwin2.0}
& --  & 100K+ & Autonomous & Bimanual tasks; stacking 
& \xmark & \xmark & \xmark & \xmark \\
VLABench~\cite{zhang2025vlabench}
& 6 & -- & Autonomous & Spatial/symbolic reasoning
& \cmark & \xmark & \cmark & \xmark \\
InstructMove~\cite{zhao2026instructmovetextindispensablebenchmarkinstructionfollowing}
& 4 & 400 &     -- & Target/placement grounding 
& \cmark & \xmark & \xmark & \xmark \\
SlotBench~\cite{hu2026anyslotgoalconditionedvisionlanguageactionpolicies}
& 9 & 500 &     -- & Ordinal slots; precise placement 
& \cmark & \xmark & \xmark & \xmark \\
RoboSPA~\cite{fan2026robospavlamodelssimple}
& 10  & 527K & Auto + Expert & Relations; counts; procedures
& \cmark & \xmark & \cmark & \xmark \\
Spa-Bench~\cite{tiensmith2026spabenchrealrobotbenchmarkspatial}
& 6 & 1.2K & Teleoperation & Relations; ordinals; counts 
& \cmark & \xmark & \xmark & \xmark \\
\midrule
\rowcolor{gray!12}
\textbf{\datasetstyle (Ours)}
& \textbf{9} & \textbf{50K} & Autonomous & Selection; constraints; composition
& \cmark & \cmark & \cmark & \cmark \\
\bottomrule
\end{tabular}%
}
\end{table*}
\section{Related works}

\noindent \textbf{Vision-Language Action Models (VLA).} 
Generalist VLA policies roughly fall into autoregressive approaches~\cite{brohan2022rt,kim2024openvla,li2025unified,li2024manipllm,pertsch2025fast,wen2025tinyvla,goyal2025vla} and flow/diffusion-based approaches~\cite{intelligence2025pi05,bjorck2025gr00t,pi2026pi07,li2024cogact,wen2025diffusionvla,ye2026world,kim2026cosmos}, while recent geometry-specialized VLAs further inject explicit 3D spatial priors and representation alignment~\cite{qu2025spatialvla,li2026spatial,zhang2025spatial,han2026geometric}. While these methods have significantly advanced overall performance, they are predominantly evaluated on coarse, semantics-heavy tasks, leaving \datasetstyle to systematically test whether generalist and geometry-aware VLAs truly achieve quantitative physical understanding. 
In particular, strong performance on conventional manipulation benchmarks does not necessarily indicate whether a policy can distinguish numerical variations in language instructions and translate them into proportionally accurate physical actions.

\noindent \textbf{Spatial Understanding Datasets in VLA.} Our work is closely related to the spatial understanding problem in VLA, which requires policies to perceive and mentally reason about objects and the space around them. Recent datasets supervise spatial grounding via 2D/3D relation and free-space affordance annotations~\cite{song2025robospatial}, image-space keypoint and depth-aware referring targets~\cite{yuan2024robopoint,zhou2026roborefer}, or intermediate bounding-box, affordance, and trajectory reasoning traces~\cite{ji2025robobrain}, while simulation suites evaluate scene-graph-driven instruction following, continuous relative object states, and relational planning~\cite{genmanip,gong2023arnold,zhang2025vlabench}. Crucially, however, all prior datasets remain confined to \emph{qualitative} relations (\eg, ``left of,'' ``inside''), 2D image-space proxies (\eg, keypoints and pixel traces), or coarse relative ratios (\eg, ``half open''), never requiring policies to ground and execute exact physical units. \datasetstyle stands apart as the first large-scale manipulation dataset and benchmark built around explicit \emph{quantitative} physical specifications, coupling 50K collision-free trajectories and parametric 3D assets with metric 3D scene graphs to unlock millimeter- and centimeter-level understanding, constrained control, and long-horizon planning.

\noindent \textbf{Connection to Spatial Understanding Benchmarks in Vision Foundation Models (VFMs).} To better evaluate this spatial understanding ability of VLA, it is helpful to discuss the extensive progress made in VFMs~\cite{wang2025vggt, wang2026vggtomega, radford2021learning, oquab2023dinov2, blattmann2023stable}, upon which VLAs are built. A broad range of works has been introduced, from 2D-based~\cite{9010884, tong2024cambrian, wasi2026spatialab, fu2024blink, li2023seed} to 3D space~\cite{azuma2022scanqa, wang2024embodiedscan, ma2023sqa3dsituatedquestionanswering, ma20253dsrbench, yang2026mmsi, zhang2025open3d, khanal2026scenebench}, from static problems~\cite{wang2024picture, huang2026surprise3d} to dynamic paradigms~\cite{bansal2025videophy, motamed2026generative, tragoudaras2025evaluating, Sun_2025_CVPR}, and from relative questions~\cite{liu2025can, zhang2026spinbench, kim2026diagnosing, li2026viewspatial} to metric data~\cite{cheng2024spatialrgptgroundedspatialreasoning,chen2026sd, yang2025thinkingspacemultimodallarge, li2025quantiphy, xi2026metric, nguyen2026spatialquery}. A common conclusion of these works is that VFMs have not yet achieved reliable spatial intelligence, which potentially causes cascading failures in VLAs, where an additional \textit{action decoder} is introduced. Moreover, unlike prior VFM works, which mostly produce interpretable outputs (e.g., images, text, point clouds), VLAs instead output kinematic values that are difficult to interpret visually, motivating \datasetstyle's closed-loop, tolerance-aware evaluation and fine-grained failure diagnostics to directly measure how perceptual deficits translate into physical execution errors.

\section{\datasetstyle}
\begin{figure*}[t]
    \centering
    \includegraphics[width=\textwidth]{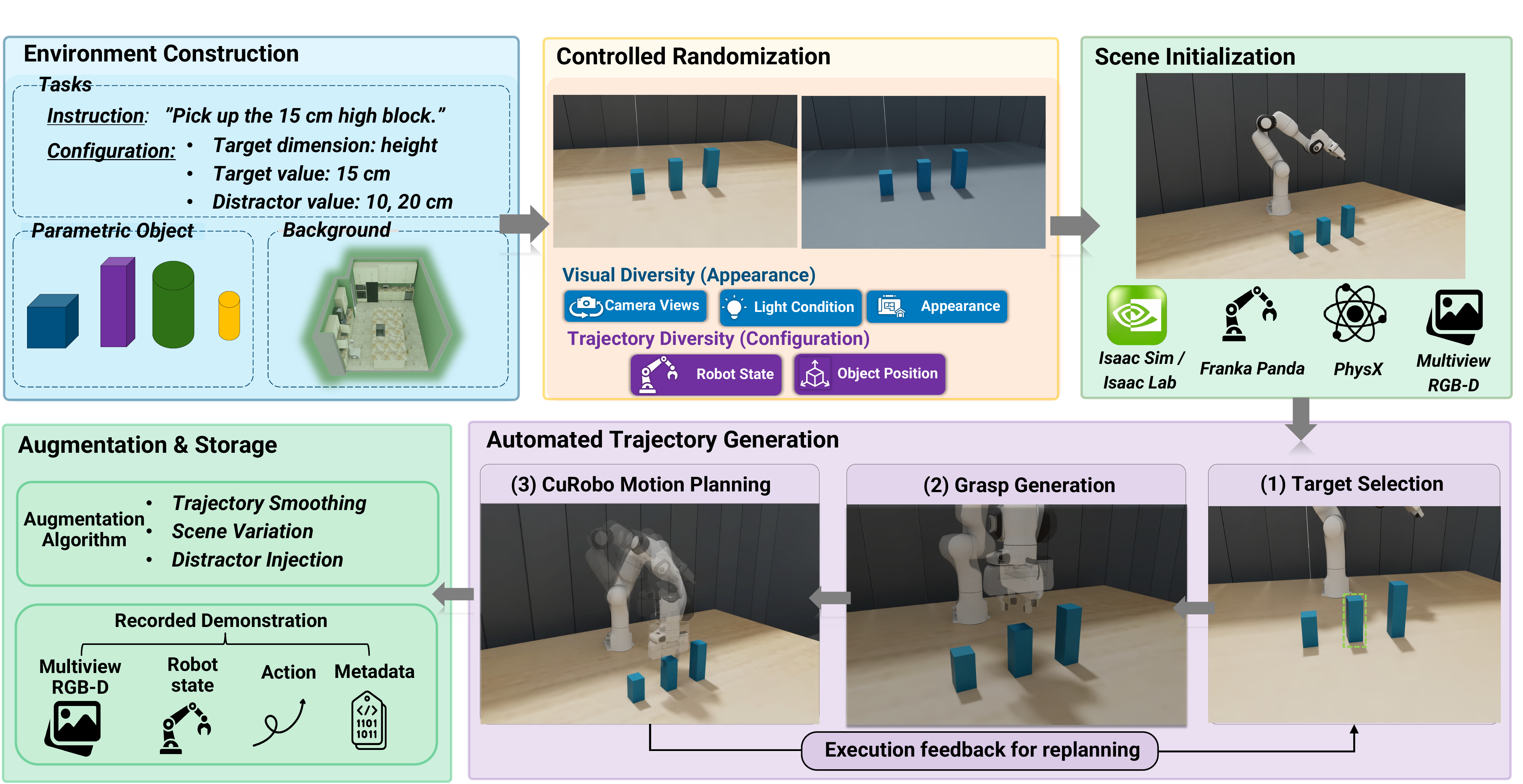}
    \caption{
    \textbf{Autonomous data collection pipeline of \datasetstyle.}
    The pipeline consists of three stages:
    (1) task and asset construction with quantitative manipulation goals;
    (2) controlled domain randomization to diversify scene configurations;
    and (3) automated expert trajectory generation using cuRobo.
    Successful demonstrations are recorded with multi-view observations, robot states, and actions.
    }
    \label{fig:pipeline}
\end{figure*}

In this section, we present the task taxonomy, detailed dataset statistics, and the data creation pipeline, which are illustrated in Figure \ref{fig:statistic} and Figure \ref{fig:pipeline}, respectively.

\subsection{Task Taxonomy \& Statistics}

\noindent\textbf{Overview.} \datasetstyle comprises 50K demonstration episodes, and approximately 175 hours of robotic manipulation data recorded at 10\,Hz. Designed to systematically evaluate quantitative physical understanding and execution, \datasetstyle organizes \ul{nine} task families into \ul{three} complementary capabilities:
\textit{\ul{Spatial Understanding}}, \textit{\ul{Spatial Control}}, and \textit{\ul{Long-Horizon Planning}}. The dataset features diverse
object configurations, numerical constraints, and language instructions.

\begin{figure*}[!t]
    \centering
    \includegraphics[width=\textwidth]{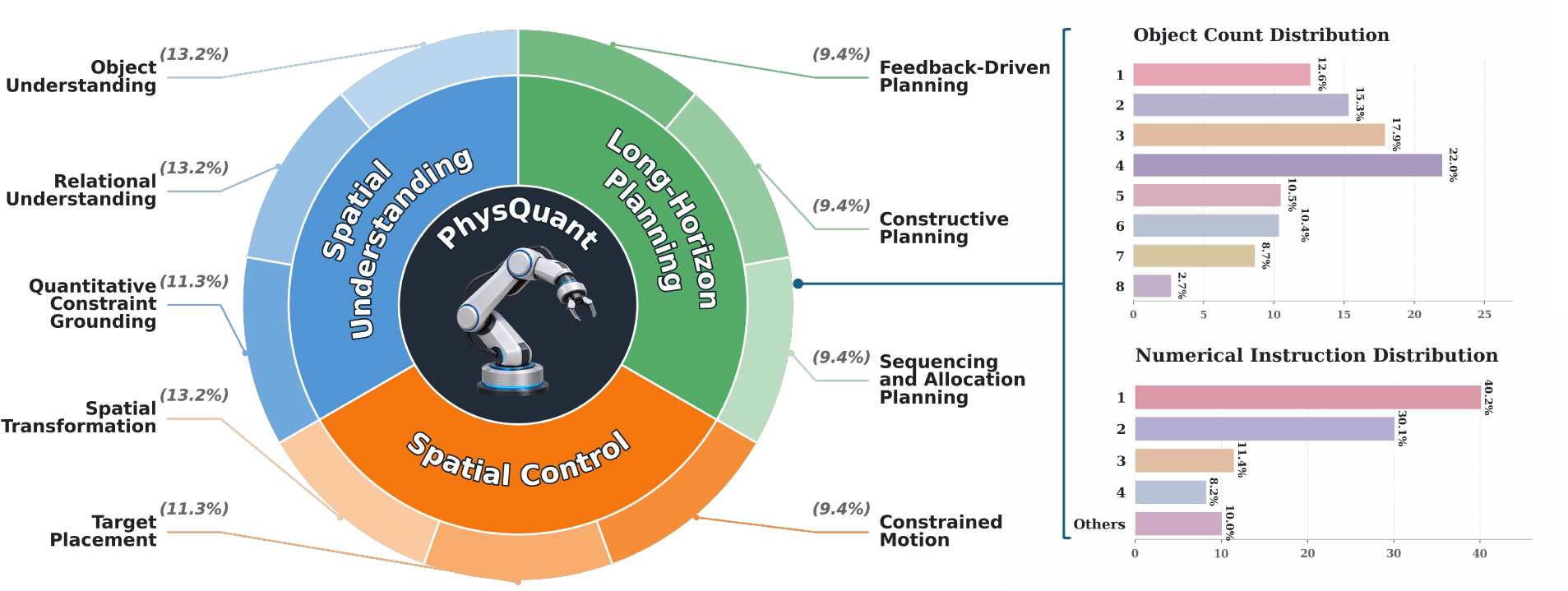}
    \caption{
    \textbf{Dataset statistics of \datasetstyle.}
    Distributions of demonstration episodes across task families, object counts per scene, and language instruction characteristics,
    highlighting the diversity of task configurations and quantitative manipulation scenarios.
    }
    \label{fig:statistic}
\end{figure*}

\noindent\textbf{Tasks.} \datasetstyle is organized into nine task families across three core capabilities as follows: (1) \textit{Spatial Understanding}, including Object Understanding, Relational Understanding, and Quantitative Constraint Grounding, which evaluate the ability to identify objects based on physical measurements, metric spatial relationships, and numerical constraints; (2) \textit{Spatial Control}, encompassing Spatial Transformation, Target Placement, and Constrained Motion, which assess the ability to execute precise manipulations under quantitative spatial constraints; and (3) \textit{Long-Horizon Planning}, covering Sequencing and Allocation Planning, Constructive Planning, and Feedback-Driven Planning, which evaluate multi-step manipulation requiring quantitative reasoning, action sequencing, and adaptation to intermediate physical states. As demonstrated in Figure~\ref{fig:statistic}, the dataset spans diverse object counts, spatial configurations, and language instructions, with systematic variations in physical attributes and numerical constraints. The varying number of objects introduces different levels of scene complexity and target ambiguity, while the number of numerical constraints per instruction increases the demands on quantitative reasoning and instruction grounding. Together, these variations expose models to a broad range of task complexities. Detailed task descriptions are provided in the Section~\ref{sup:tasks}.


\noindent\textbf{Scene Diversity.}
We construct procedurally varied tabletop manipulation scenes within a standardized robotic workspace. To improve visual diversity, we incorporate 76 room backgrounds, including 70 kitchen environments from RoboCasa~\cite{robocasa} and 6 living-room environments from InteriorAgent~\cite{gupta2026interioragent}. We additionally employ 10 tabletop appearances, including six wood and marble textures derived from ~\cite{liu2023libero}. Across episodes, object arrangements, target selections, numerical specifications, and visual appearances are varied to generate diverse task configurations while preserving the underlying quantitative objectives.

\noindent\textbf{Object Assets.}
We construct a parametric object library with configurable geometric properties and physical dimensions, including boxes, cylinders, reference objects, and manipulation-related structures. Rather than relying on fixed object instances, the library supports systematic variation in dimensions such as length, width, height, and radius. This enables the generation of visually similar objects with distinct physical measurements, allowing \datasetstyle to isolate quantitative grounding from semantic object recognition. Scene composition varies across task families: understanding tasks involve multiple candidate objects and distractors, control tasks primarily manipulate a single target with optional references, and planning tasks involve multiple objects and supporting structures.

\noindent\textbf{Annotation.}
To provide richer spatial and physical information about the environment with which robots interact, we augment each scene with a structured 3D scene graph. Specifically, each object is represented as a node containing its identity, 3D bounding box, physical dimensions, mass, and 3D position. Edges encode quantitative spatial relationships between objects, including relative displacements along the three spatial axes and metric offsets between their bounding boxes. Unlike conventional scene graphs that primarily capture qualitative relationships (e.g., left of or above), our annotations explicitly represent spatial relationships in physical units. These annotations provide structured geometric and physical context to support quantitative spatial reasoning, precise manipulation, and physically grounded robot learning.

\subsection{Construction Pipeline}

\noindent \textbf{Embodiments.}
We build \datasetstyle upon NVIDIA Isaac Sim~\cite{nvidia2026isaacsim} and Isaac Lab~\cite{mittal2025isaac}, using a Franka Panda robot with a 7-DoF arm and a parallel gripper. The simulation operates at 120 Hz with a control frequency of 30 Hz. Multiple camera viewpoints provide visual observations for manipulation tasks.

\noindent \textbf{Environment Construction.}
Each task is procedurally instantiated from a configuration specifying the scene, objects, numerical constraints, and manipulation goal. We vary physical dimensions, target values, and distractor configurations to avoid biases toward canonical object sizes or frequently occurring measurements. Challenging distractors with similar dimensions are introduced to assess fine-grained quantitative discrimination.

\noindent\textbf{Domain Randomization.}
To enhance diversity, we randomize camera positions ($\pm5$ cm), fields of view ($\pm5^\circ$), lighting intensity ($0.5$--$1.5\times$), object positions ($\pm10$ cm), orientations ($\pm180^\circ$), and robot joint positions ($\pm0.09$ rad). A randomization factor $\alpha\in[0,1]$ scales these variations, ranging from fixed configurations ($\alpha=0$) to full randomization ($\alpha=1$).

\noindent\textbf{Generation and Storage.}
We employ an automated expert controller instead of human teleoperation. Leveraging privileged geometric information, the controller identifies target objects, generates grasp poses and motion waypoints, and executes manipulation primitives using cuRobo for collision-aware trajectory planning and feedback-driven control. Task-specific evaluators verify execution success against numerical constraints. Successful demonstrations are recorded at 10 Hz, including multi-view RGB observations at $224\times224$ resolution, optional depth observations, robot states, actions, and task metadata. All trajectories are stored in HDF5 format, with support for LeRobot export.

\section{Benchmark Evaluation}

\subsection{Evaluation Setup}

\paragraph{Benchmark Models.}
We evaluate three representative categories of models. \textit{Generalist VLAs} include OpenVLA~\cite{openvla}, $\pi_{0.5}$~\cite{intelligence2025pi05}, and GR00T-N1.7~\cite{gr00t-n1}, while \textit{Geometry-Specialized Models} comprise SpatialVLA~\cite{qu2025spatialvlaexploringspatialrepresentations}, GAM~\cite{han2026geometric}, Spatial Forcing~\cite{li2026spatial}, and FALCON~\cite{zhang2026spatialactionsgroundingvisionlanguageaction}. All VLA models are trained and evaluated under a single-task setting, with performance assessed on 50 held-out evaluation episodes per task. Additionally, we consider \textit{LLM-as-Policy}, evaluating GPT-6 Astra as a direct robotic policy with 10 rollouts per task due to evaluation costs.


\noindent \textbf{Evaluation Metrics.} We utilize two metrics for performance assessment. \textbf{Success Rate (SR)} measures the percentage of episodes in which the entire task is completed while satisfying all quantitative constraints within predefined tolerances. \textbf{Subtask Completion Rate (SCR)} quantifies partial task progress as the fraction of successfully completed subtasks, regardless of whether  overall task succeeds.

\subsection{Benchmark Results}

\definecolor{groupblue}{RGB}{225,237,249}
\begin{figure*}[htbp]
\centering

\noindent\makebox[\textwidth][l]{%
    \begin{minipage}[t]{0.66\textwidth}
        \vspace{0pt}

        \captionof{table}{\textbf{Performance comparison on \datasetstyle.}
Task success rates (\%) across nine task families.
The overall score is the macro-average across all families.
Best and second-best VLA results are highlighted in
\textbf{bold} and \underline{underline}, respectively.
GPT-6 Astra is reported as direct policy,
with success rate over 10 rollouts per task.}
        \label{tab:main_results}
        \centering
        \resizebox{\linewidth}{!}{%

\begin{tabular}{@{}l|ccc|cccc|c@{}}
\toprule

\multirow{3}{*}{\textbf{Physical understanding}}
& \multicolumn{3}{c|}{\textbf{Generalist}}
& \multicolumn{4}{c|}{\textbf{Geometry}}
& \textbf{LLM} \\
\cmidrule{2-9}

& \multirow{2}{*}{$\boldsymbol{\pi_{0.5}}$}
& {GR00T}
& {Open}
& \multirow{2}{*}{GAM}
& {Spatial}
& {Spatial}
& \multirow{2}{*}{FALCON}
& {GPT-6} \\

&
& {N1.7}
& {VLA}
&
& {VLA}
& {Forcing}
&
& {Astra} \\

\midrule

\rowcolor{groupblue}
\multicolumn{9}{l}{
\textbf{Spatial Understanding}
} \\

Object Understanding
& 4.0 & 0.0 & 2.0
& \underline{6.0} & \textbf{8.0}
& 4.0 & 4.0 & 20 \\

Relational Understanding
& \underline{2.0} & 0.0 & \underline{2.0}
& \textbf{4.0} & \textbf{4.0}
& 0.0 & \underline{2.0} & 20 \\

Quantitative Constraint Grounding
& 0.0 & 0.0 & 0.0
& \textbf{2.0} & \textbf{2.0}
& \textbf{2.0} & \textbf{2.0} & 20 \\

\midrule

\rowcolor{groupblue}
\multicolumn{9}{l}{
\textbf{Spatial Control}
} \\

Spatial Transformation
& 2.0 & 0.0 & 0.0
& \underline{4.0} & \textbf{6.0}
& 2.0 & 0.0 & 20 \\

Target Placement
& \underline{2.0} & 0.0 & \underline{2.0}
& \underline{2.0} & \textbf{4.0}
& \underline{2.0} & \underline{2.0} & 10 \\

Constrained Motion
& 0.0 & 0.0 & 0.0
& \textbf{2.0} & \textbf{2.0}
& 0.0 & 0.0 & 20 \\

\midrule

\rowcolor{groupblue}
\multicolumn{9}{l}{
\textbf{Long-Horizon Planning}
} \\

Sequencing and Allocation Planning
& 0.0 & 0.0 & 0.0
& \textbf{2.0} & \textbf{2.0}
& \textbf{2.0} & 0.0 & 0 \\

Constructive Planning
& 0.0 & 0.0 & 0.0
& 0.0 & \textbf{2.0}
& \textbf{2.0} & 0.0 & 0 \\

Feedback-Driven Planning
& 0.0 & 0.0 & 0.0
& \textbf{2.0} & \textbf{2.0}
& \textbf{2.0} & 0.0 & 0 \\

\midrule

\textbf{Overall Average}
& 1.1
& 0.0
& 0.7
& \underline{2.7}
& \textbf{3.6}
& 1.8
& 1.1
& 12.2 \\

\bottomrule
\end{tabular}

        }

    \end{minipage}%
    \hspace{0.02\textwidth}%
    \begin{minipage}[t]{0.32\textwidth}
        \vspace{0pt}
        \centering
        \includegraphics[
            width=\linewidth
        ]{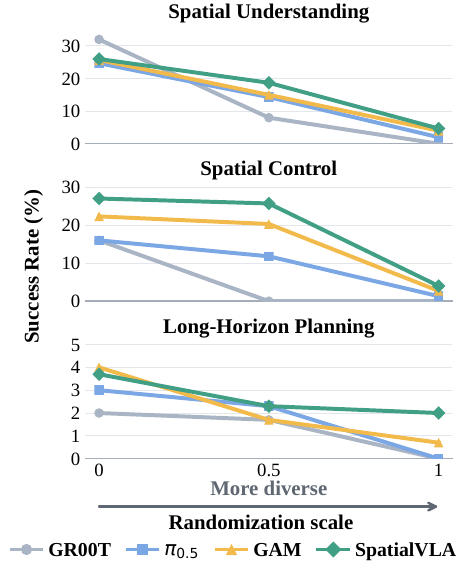} \vspace{-2em}
\captionof{figure}{
            \textbf{Effect of scene diversity on policy learning.} 
        }
        \label{fig:diversity}

    \end{minipage}%
}

\end{figure*}

Table~\ref{tab:main_results} summarizes the performance on
\datasetstyle and highlights four key findings:
\textit{\textbf{(1)} Quantitative robotic manipulation remains
extremely challenging.} All evaluated models achieve remarkably low success rates, with the best-performing model reaching only 3.6\%, revealing substantial limitations in grounding numerical instructions into accurate physical actions.
\textit{\textbf{(2)} Geometry-specialized models outperform generalist VLAs.} SpatialVLA and GAM achieve the highest overall scores of 3.6\% and 2.7\%, respectively, suggesting that incorporating explicit 3D spatial information and geometry-aware representations can benefit quantitative understanding and manipulation.
\textit{\textbf{(3)} Long-horizon quantitative planning remains a major bottleneck.}
Generalist VLAs fail across all three long-horizon task
families, while geometry-specialized models achieve at most 2.0\% success, highlighting the difficulty of coordinating multi-step actions under numerical constraints.
\textit{\textbf{(4)} Frontier LLMs exhibit limited quantitative manipulation capabilities.}
GPT-6 Astra achieves an overall success rate of 12.2\%, demonstrating partial success in Spatial Understanding and Spatial Control but failing across all Long-Horizon Planning tasks. Although evaluated under a separate 10-rollout protocol, these results further highlight the challenges of translating quantitative reasoning into reliable robotic actions.

\noindent\textbf{Subtask Completion in Long-Horizon Planning.}
We further assess partial task progress using Subtask Completion Rate (SCR), focusing on Long-Horizon Planning, where tasks require multiple interdependent actions. As shown in Table~\ref{tab:scr}, SpatialVLA achieves the highest average SCR (3.88\%), followed by GAM (3.71\%) and Spatial Forcing (3.44\%). In contrast, GR00T achieves zero SCR across all tasks, with observed failures primarily involving manipulation errors and an inability to execute meaningful task-directed actions. Overall, the consistently low SCR values indicate that current VLAs struggle not only with completing long-horizon tasks but also with reliably executing intermediate manipulation steps.

\begin{table}[t]
\centering
\caption{
Performance on SCR(\%) regarding Long-Horizon Planning.
}
\label{tab:scr}

\setlength{\tabcolsep}{5pt}
\renewcommand{\arraystretch}{1.12}
\small

\resizebox{\columnwidth}{!}{%
\begin{tabular}{@{}lcccc@{}}
\toprule
\textbf{Model}
& \textbf{\shortstack{Sequencing \&\\Allocation}}
& \textbf{\shortstack{Constructive\\Planning}}
& \textbf{\shortstack{Feedback-Driven\\Planning}}
& \textbf{Average} \\
\midrule

$\pi_{0.5}$
& 1.50 & 1.25 & 2.00 & 1.58 \\

GR00T-N1.7
& 0.00 & 0.00 & 0.00 & 0.00 \\

OpenVLA
& 0.25 & 0.75 & 0.56 & 0.52 \\
\midrule

GAM
& \underline{3.14} & \underline{4.33}
& \underline{3.67} & \underline{3.71} \\

SpatialVLA
& \textbf{3.57} & \textbf{4.52}
& 3.56 & \textbf{3.88} \\

Spatial Forcing
& 2.73 & 3.25
& \textbf{4.33} & 3.44 \\

FALCON
& 1.40 & 2.56
& \underline{3.67} & 2.54 \\

\bottomrule
\end{tabular}%
}
\end{table}

\begin{figure*}
    \centering
    \includegraphics[width=\linewidth]{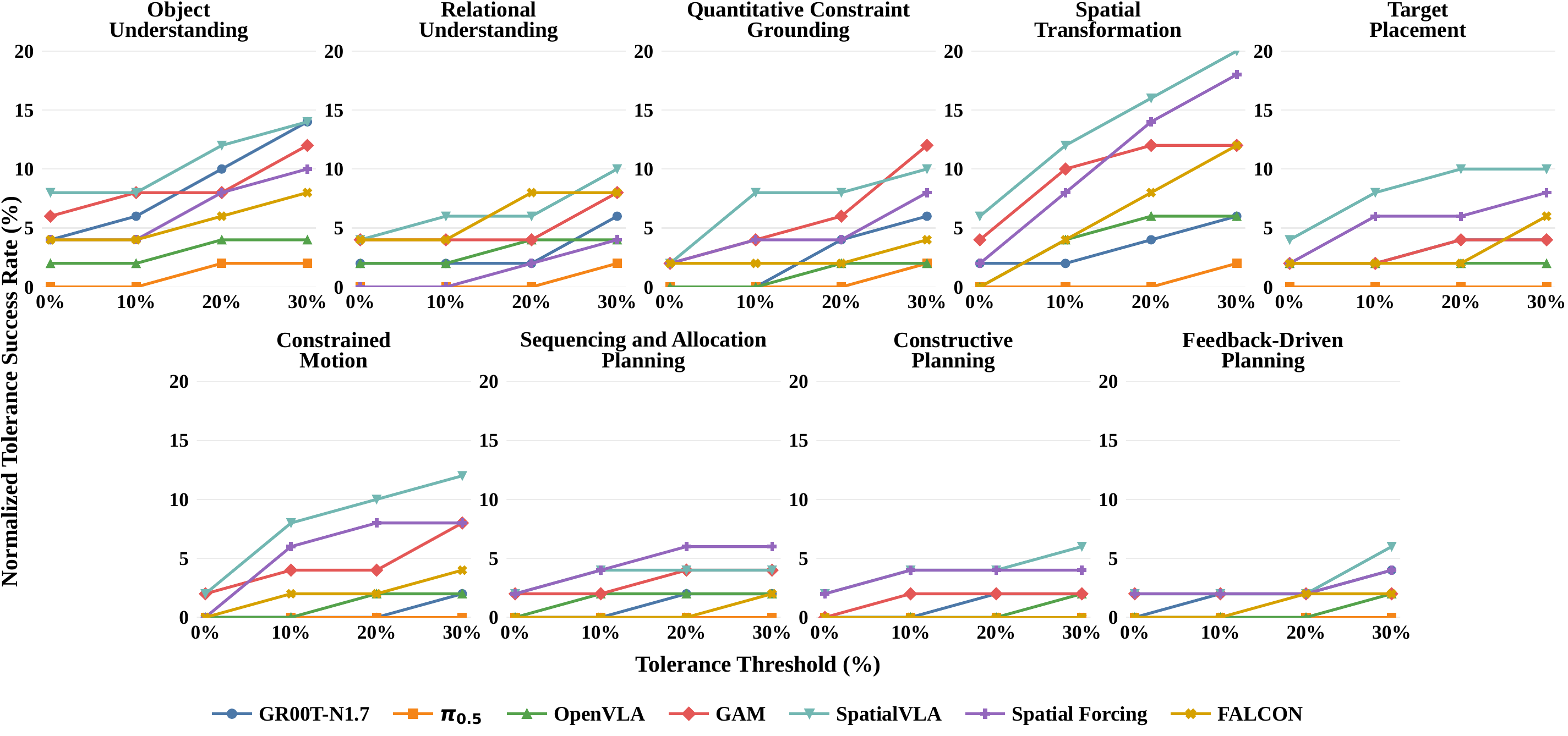}
    \caption{
    \textbf{Sensitivity to success tolerance on \datasetstyle.}
    Success rates (\%) of seven VLA models across nine task families under varying numerical tolerances. 
    }
    \label{fig:tolerance}
\end{figure*}

\noindent\textbf{Sensitivity to Success Tolerance.}
We introduce the \textit{Normalized Tolerance Success Rate} (NTSR@$ \tau $) to assess performance under relaxed numerical constraints. For an episode with $N$ quantitative constraints, we define

\begin{equation}
\mathrm{NTSR}@\tau =
\mathbb{I}\left[
|\hat{q}_j-q_j^*|
\leq \epsilon_j+\tau D_j,\
\forall j\in\{1,\ldots,N\}
\right].
\end{equation}

where $\hat{q}_j$ and $q_j^*$ denote the achieved and target values, $\epsilon_j$ is the original tolerance, and $D_j$ is the maximum feasible deviation within the predefined physical range or workspace. We consider $\tau\in\{0\%, 10\%, 20\%, 30\%\}$, with $\tau=0\%$ recovering the original numerical success criterion.  As illustrated in Fig.~\ref{fig:tolerance}, relaxing numerical constraints yields only marginal improvements across the nine task families, suggesting that VLA failures extend beyond numerical precision limitations

\subsection{Diagnostic Studies}

\noindent\textbf{Effect of Scene Diversity on Policy Learning.}
To investigate the low success rates in the main benchmark, we evaluate four VLA models under three randomization levels: \textit{Fixed} ($\alpha=0$), \textit{Moderate} ($\alpha=0.5$), and \textit{Full} ($\alpha=1.0$). As shown in Fig.~\ref{fig:diversity}, we observe three key findings:
\textit{\textbf{(1)} Task learnability.} All models improve under reduced randomization, with GR00T reaching 32\% success in Spatial Understanding under fixed configurations, demonstrating that the dataset provides learnable supervision.
\textit{\textbf{(2)} Generalization difficulty.} Performance declines substantially as scene diversity increases, highlighting the difficulty of quantitative manipulation across varied configurations.
\textit{\textbf{(3)} Persistent planning challenges.} Long-Horizon Planning remains difficult even under fixed configurations, indicating limitations beyond scene diversity. These results indicate that the challenges extend beyond scene diversity, highlighting \datasetstyle as a benchmark with learnable tasks that nevertheless place substantial demands on the generalization capabilities of current VLA models.

\begin{figure}
    \centering
    \includegraphics[width=\linewidth]{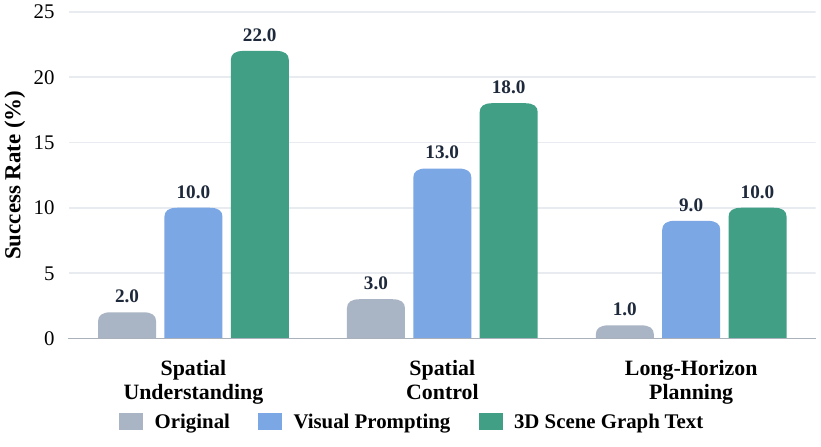}
    \caption{Impact of additional spatial and physical information (3D scene graph text) on $\pi_{0.5}$.}
    \label{fig:ablation}
\end{figure}

\noindent\textbf{Impact of Spatial and Physical Grounding.}
We further examine whether explicit spatial and physical priors can improve the quantitative understanding and manipulation capabilities of $\pi_{0.5}$. We consider three settings:
(1) \textit{Original}, using only the original language instruction;
(2) \textit{Visual Prompting}, providing explicit spatial cues through visual annotations;
and (3) \textit{3D Scene Graph Text}, augmenting instructions with textual descriptions of object geometry, physical attributes, and spatial relationships.
For each capability, we sample 100 trajectories covering diverse task configurations and quantitative constraints. We separately fine-tune $\pi_{0.5}$ under each setting and evaluate the resulting models on the same held-out episodes to ensure a fair comparison.
As illustrated in Fig.~\ref{fig:ablation}, both forms of additional grounding improve performance across all three capabilities, with 3D Scene Graph Text yielding the largest gains of 20, 15, and 9 percentage points over the original setting in Spatial Understanding, Spatial Control, and Long-Horizon Planning, respectively. These findings suggest that explicit spatial and physical information can improve quantitative grounding and manipulation, although overall performance remains limited, leaving substantial room for further research on more effective spatial representations and their integration into VLA models.

\begin{figure}[t]
    \centering
    \includegraphics[width=\linewidth]{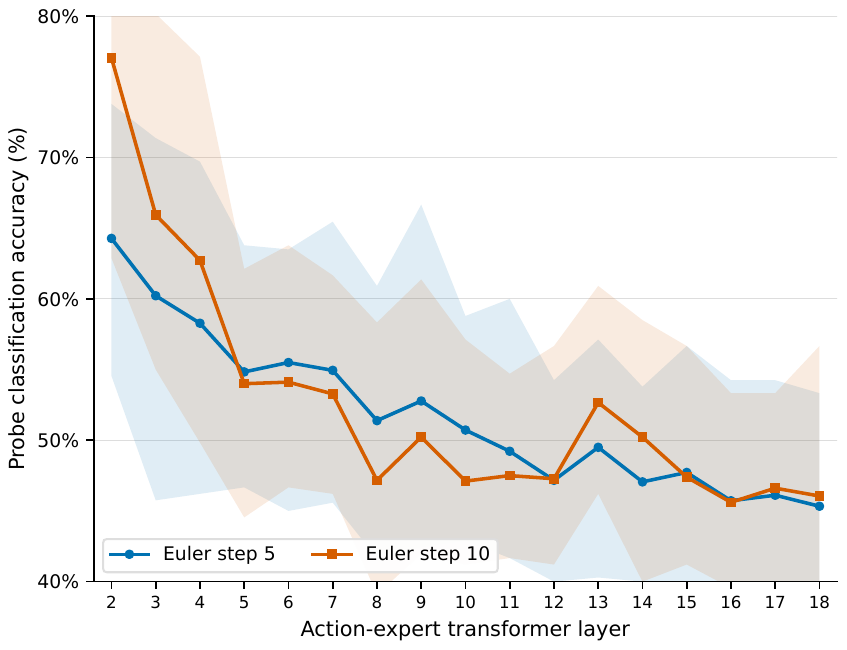}
    \caption{
    \textbf{Layer-wise decodability of quantitative information.}
    Linear-probe accuracy for predicting requested movement distances
    (10, 20, and 30 cm) from $\pi_{0.5}$ action-expert representations
    at Euler steps 5 and 10. Solid lines show mean accuracy across
    30 scene-group splits, with shaded regions indicating the
    2.5th--97.5th percentiles.
    }
    \label{fig:distance_probe}
\end{figure}

\noindent \textbf{Quantitative Information in Action Representations.}
To investigate how quantitative instructions are represented during action generation, we conduct a layer-wise probing analysis of $\pi_{0.5}$ as a representative flow-based VLA. 
We construct 100 scenes and perform counterfactual
instruction interventions by varying only the requested movement distance (10, 20, or 30 cm), while holding visual observations, robot states, and initial action noise fixed. This controlled setup isolates the influence of numerical instructions on action representations. Linear probes are trained to predict the requested distance from intermediate action-expert representations, with evaluation repeated across 30 scene-group splits. As shown in Fig.~\ref{fig:distance_probe}, numerical distance information becomes progressively less linearly decodable across deeper transformer layers. At Euler step 10, probe accuracy decreases from 77\% at layer 2 to 46\% at layer 18, with a similar decline from 64\% to 45\% at Euler step 5. These findings indicate that, although numerical information is readily accessible in early representations, its linear separability diminishes in deeper action-expert layers. While reduced decodability does not necessarily imply information loss, this trend suggests a potential representational limitation relevant to precise metric control.


\subsection{Failure Analysis}
\label{sec:failure_analysis}
To better understand the limitations of existing VLAs in quantitative manipulation, we analyze failed rollouts across the three core capabilities. We identify five representative failure types: target grounding error, metric control error, manipulation execution error, temporal order error, and action stagnation. The error distributions vary across capabilities, revealing distinct challenges in quantitative understanding, precise control, and long-horizon planning. Detailed definitions and additional examples of each failure type are provided in Section~\ref{sup:failure}.

\begin{figure}
    \centering
    \includegraphics[width=\linewidth]{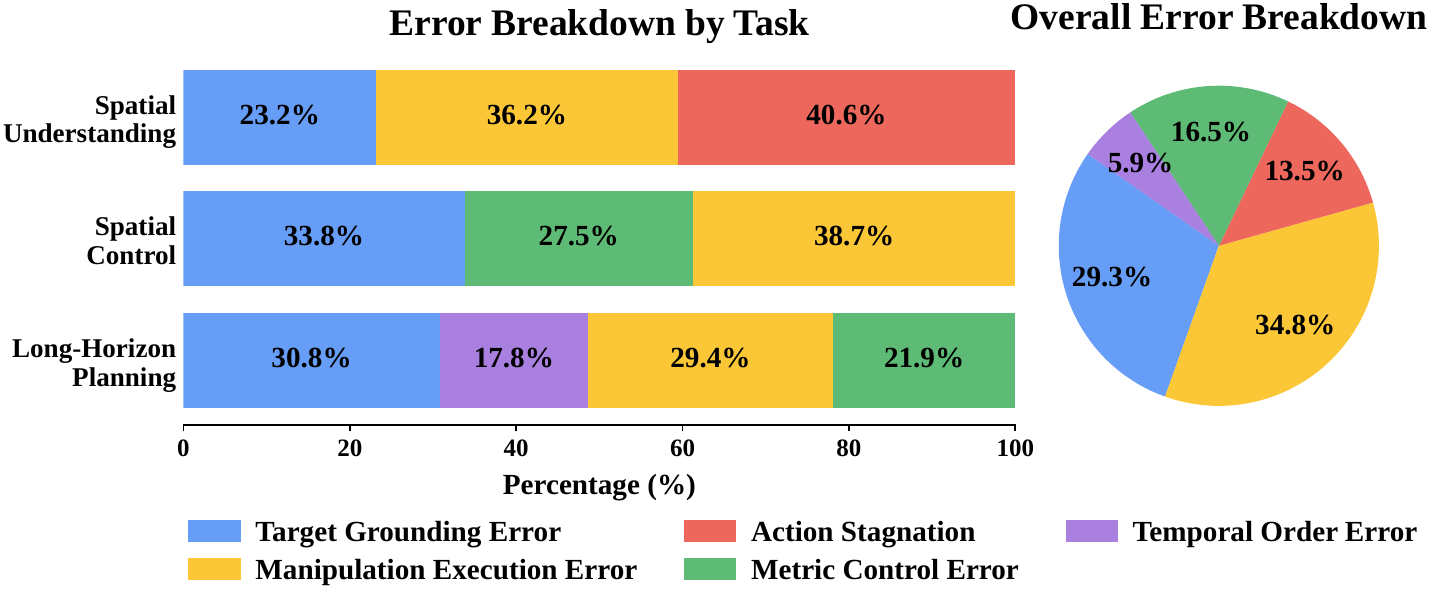}
    \caption{Distribution of failure types across three core capabilities, overall error breakdown.}
    \label{fig:error_distribution}
\end{figure}

\noindent\textbf{Error Distribution.}
As reported in Fig.~\ref{fig:error_distribution}, target grounding and manipulation execution errors persist across all capabilities, highlighting common challenges in object identification and action execution. Spatial Understanding is particularly affected by action stagnation, where models fail to initiate meaningful actions, while Spatial Control struggles with precise metric execution and Long-Horizon Planning with maintaining correct action sequences.

\noindent\textbf{Qualitative Analysis.}
Representative failure examples observed in \datasetstyle reveal distinct limitations of current VLAs. Target grounding errors occur when models select objects that do not satisfy the specified numerical properties. Metric control errors arise when executed transformations deviate from the requested spatial goals or constraints. Manipulation execution errors reflect failures in grasping, placing, or constructing objects, even when the intended target is identified. Temporal order errors involve incorrect execution sequences, while action stagnation occurs when models repeatedly generate actions without meaningful task progress. These observations highlight that quantitative manipulation requires not only accurate physical understanding but also precise execution and reliable planning.
\begin{figure}
    \centering
    \includegraphics[width=\linewidth]{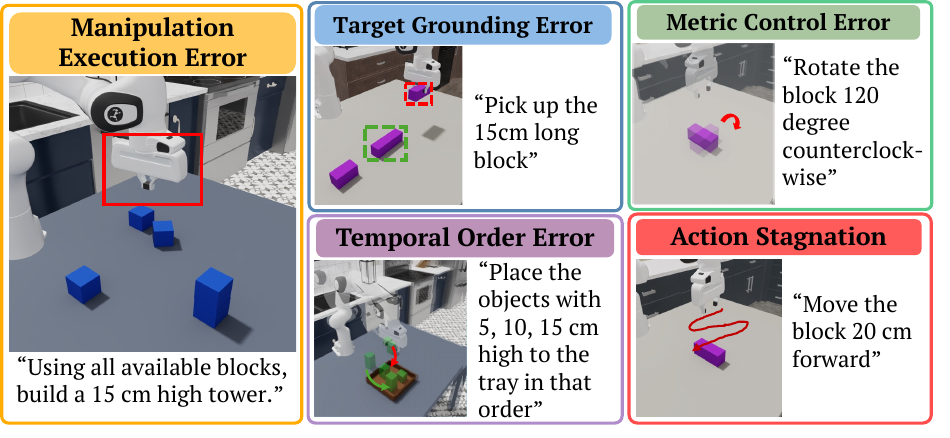}
    \caption{Qualitative examples of representative failure modes observed in \datasetstyle.}
    \label{fig:qualitative_failure}
\end{figure}

\section{Conclusion \& Discussion}
We present \datasetstyle, a large-scale robotic manipulation benchmark for evaluating quantitative physical understanding and execution across nine task families spanning Spatial Understanding, Spatial Control, and Long-Horizon Planning. Supported by a scalable autonomous data collection pipeline, \datasetstyle enables systematic evaluation under diverse physical and spatial configurations. Extensive experiments reveal substantial limitations in current VLA models, particularly in grounding numerical instructions into reliable robotic actions. Further analyses highlight the challenges posed by environmental diversity and the benefits of explicit spatial and physical information. We hope \datasetstyle will advance the development of more quantitatively grounded and reliable robotic agents.

\noindent\textbf{Discussion.}
While \datasetstyle provides a systematic evaluation of quantitative robotic manipulation, it is limited to simulation, leaving real-world generalization and sim-to-real transfer unexplored. Although our simulation pipeline incorporates diverse object configurations and domain randomization, real-world environments introduce challenges, including perception noise, calibration errors, and discrepancies in physical dynamics. Furthermore,  benchmark primarily focuses on geometric and spatial properties, without evaluating other physical attributes such as mass, friction, and deformability, which are essential for physical reasoning and manipulation. Future work will extend \datasetstyle to real-world robotic settings, investigate robustness of VLA models under sim2real transfer, and incorporate richer physical properties and interactions to enable a comprehensive assessment of quantitative physical understanding.

\section*{LLM Usage Statement}
OpenAI ChatGPT was used to assist with language editing. The authors are responsible for verifying all mathematical derivations, experimental results, references, and scientific claims in the final manuscript.

{
    \small
    \bibliographystyle{ieeenat_fullname}
    \bibliography{main}
}

\clearpage
\setcounter{page}{1}
\maketitlesupplementary

\paragraph{Overview} This supplementary material provides additional dataset curation details and experimental analyses to support the findings of \datasetstyle. We first clarify the benchmark scope, which focuses on quantitative physical understanding in robotic manipulation, emphasizing absolute metric grounding, geometric reasoning, precise spatial control, and multi-step planning under numerical constraints. Rather than comprehensively modeling all aspects of physical interaction, \datasetstyle primarily considers measurable geometric and spatial properties, including object dimensions, distances, orientations, and spatial relationships, while properties such as mass, friction, and deformability remain outside its current evaluation scope.

We then present detailed descriptions of the nine task families and their variants, together with additional information on dataset generation, annotations, and evaluation protocols. Finally, we provide extended experimental analyses and evaluate four additional robotic policies including MolmoAct2, Cosmos Policy, PiRL, and LaWAM to further examine the challenges of quantitative manipulation across different policy architectures and learning approaches.

\section{Task Taxonomy and Descriptions}
\label{sup:tasks}

We provide detailed descriptions of the nine task families in \datasetstyle, organized into three core capabilities: \textit{Spatial Understanding}, \textit{Spatial Control}, and \textit{Long-Horizon Planning}. Each capability evaluates a distinct aspect of quantitative robotic manipulation, ranging from grounding numerical specifications in observed scenes to executing precise actions and coordinating multiple interdependent steps.

\noindent\textbf{(1) Spatial Understanding.}
This capability evaluates whether VLA models can identify and select objects based on measurable geometric properties and quantitative spatial relationships. \textit{Object Understanding} requires grounding numerical dimensions, such as length, width, height, surface area, and volume, to distinguish objects with potentially similar appearances but different physical measurements. \textit{Relational Understanding} examines the ability to interpret metric relationships between objects, including absolute positions, directional offsets, center-to-center distances, surface clearances, and relative orientations. Unlike qualitative spatial relations, these tasks require identifying objects that satisfy explicitly specified numerical measurements. \textit{Quantitative Constraint Grounding} further introduces numerical intervals, thresholds, tolerances, and multiple simultaneous geometric conditions, requiring models to identify objects that satisfy all specified constraints. As illustrated in Table~\ref{tab:qual_su}, representative demonstrations include selecting objects by their dimensions, identifying objects at specified metric distances from references, and grounding constraints involving multiple geometric attributes.

\noindent\textbf{(2) Spatial Control.}
This capability assesses whether VLA models can translate numerical instructions into accurate physical manipulation. \textit{Spatial Transformation} requires executing specified translations and rotations, including multi-axis movements and rotations around designated axes while preserving additional pose constraints. \textit{Target Placement} evaluates the ability to position objects at quantitatively defined locations relative to workspace coordinates or reference objects, satisfying specified offsets, distances, and orientations. \textit{Constrained Motion} extends these requirements to object trajectories, where models must follow numerical waypoints, maintain minimum obstacle clearances, preserve orientations, or remain within designated spatial regions throughout execution. Table~\ref{tab:qual_sc} presents representative demonstrations involving metric object translations, precise relative placement, and obstacle-aware movements under geometric constraints. These tasks evaluate not only whether the intended manipulation is performed, but also whether its resulting object state or trajectory satisfies the requested numerical conditions.

\noindent\textbf{(3) Long-Horizon Planning.}
This capability investigates the ability to coordinate multiple manipulation actions while satisfying quantitative objectives and dependencies. \textit{Sequencing and Allocation Planning} requires selecting, ordering, and distributing objects according to numerical properties, such as arranging objects by height or assigning them to designated locations based on dimensional thresholds. \textit{Constructive Planning} involves assembling multiple objects into structures with specified geometric properties, including target heights, lengths, and spatial arrangements. Successful execution requires reasoning about the dimensions and placement of individual components to achieve the desired final configuration. \textit{Feedback-Driven Planning} introduces dependencies between successive actions, where subsequent decisions depend on intermediate physical states or measurements obtained after earlier manipulations. As illustrated in Table~\ref{tab:qual_lhp}, representative tasks include quantitatively ordered object allocation, constructing structures with target dimensions, and adjusting subsequent placements based on achieved object positions or accumulated structure heights. These tasks examine whether models can maintain quantitative consistency across multiple interdependent actions rather than executing isolated manipulation primitives.

Tables~\ref{tab:supp_su}--\ref{tab:supp_lhp} provide the complete taxonomy of task variants and representative language instructions for the three capabilities. The corresponding qualitative demonstrations in Figures~\ref{tab:qual_su}, \ref{tab:qual_sc}, and \ref{tab:qual_lhp} illustrate their execution scenarios and geometric constraints. Across all task families, object configurations, numerical targets, and spatial arrangements are systematically varied to evaluate quantitative grounding under diverse manipulation conditions.

\providecommand{\rotcat}[1]{\rotatebox[origin=c]{90}{\scriptsize\bfseries #1}}

\begin{table*}[t]
\centering
\caption{\textbf{Spatial Understanding task variants.}
Representative task variants and example instructions for the three families.}
\label{tab:supp_su}
\small
\setlength{\tabcolsep}{5pt}
\renewcommand{\arraystretch}{1.13}
\begin{tabularx}{\textwidth}{@{}c p{0.27\textwidth} X@{}}
\toprule
\textbf{Family} & \textbf{Task Variant} & \textbf{Example Instruction} \\
\midrule
\multirow{7}{*}{\rotcat{\shortstack[c]{Object Understanding}}}
& Length Identification & Pick up the block with a length of 20 cm. \\
& Height Identification & Pick up the block with a height of 15 cm. \\
& Width Identification & Pick up the block with a width of 12 cm. \\
& Area Grounding & Pick up the block with a top surface area of 300 cm$^2$. \\
& Volume Grounding & Pick up the block with a volume of 4,000 cm$^3$. \\
& Multi-Dimensional Grounding & Pick up the block that is 20 cm long and 15 cm tall. \\
& Structural Dimensions & Pick up the container with an inner width of 16 cm. \\
\midrule
\multirow{6}{*}{\rotcat{\shortstack[c]{Relational \\Understanding}}}
& Absolute Position & Pick up the block whose center is at $x=20$ cm in the workspace coordinate frame. \\
& Relative Displacement & Pick up the block located 20 cm from the red block along the $x$-axis. \\
& Center Distance & Pick up the block whose center is 25 cm from the center of the blue block. \\
& Surface Clearance & Pick up the block with a 10 cm gap from the nearest surface of the red block. \\
& Directional Offset & Pick up the block located 20 cm to the right and 15 cm behind the blue block. \\
& Angular Relationship & Pick up the block oriented $90^\circ$ counterclockwise relative to the red block. \\
\midrule
\multirow{5}{*}{\rotcat{\shortstack[c]{Quantitative\\Constraint\\Grounding}}}
& Interval Constraint & Pick up the block with a height between 15 and 20 cm. \\
& Threshold Constraint & Pick up the block that is at least 20 cm long. \\
& Tolerance Constraint & Pick up the block whose height is within 2 cm of 18 cm. \\
& Multi-Attribute Constraint & Pick up the block taller than 15 cm and wider than 20 cm. \\
& Derived Quantity Constraint & Pick up the block whose top surface area exceeds 300 cm$^2$. \\
\bottomrule
\end{tabularx}
\end{table*}

\begin{table*}[t]
\centering
\caption{\textbf{Spatial Control task variants.}
Representative task variants and example instructions for the three families.}
\label{tab:supp_sc}
\small
\setlength{\tabcolsep}{5pt}
\renewcommand{\arraystretch}{1.00}
\begin{tabularx}{\textwidth}{@{}c p{0.27\textwidth} X@{}}
\toprule
\textbf{Family} & \textbf{Task Variant} & \textbf{Example Instruction} \\
\midrule
\multirow{6}{*}{\rotcat{\shortstack[c]{Spatial Transformation}}}
& \rule{0pt}{18pt}Metric Translation & Move the block 20 cm to the right of its initial position. \\
& \rule{0pt}{18pt}Multi-Axis Translation & Move the block 20 cm to the right and 15 cm forward. \\
& \rule{0pt}{18pt}Angular Rotation & Rotate the block $90^\circ$ counterclockwise around the vertical axis. \\
& \rule{0pt}{18pt}Constrained Rotation & Rotate the block $90^\circ$ while keeping its center position unchanged. \\
\midrule
\multirow{6}{*}{\rotcat{\shortstack[c]{Target Placement}}}
& \rule{0pt}{18pt}Absolute Position Placement & Place the block with its center at $(20,15)$ cm in the workspace coordinate frame. \\
& \rule{0pt}{18pt}Relative Position Placement & Place the block 20 cm to the right of the red block. \\
& \rule{0pt}{18pt}Distance-Constrained Placement & Place the block so that its nearest surface is 10 cm from the blue block. \\
& \rule{0pt}{18pt}Pose-Constrained Placement & Place the block 15 cm in front of the red block, oriented $90^\circ$ counterclockwise. \\
\midrule
\multirow{7}{*}{\rotcat{\shortstack[c]{Constrained Motion}}}
& \rule{0pt}{18pt}Waypoint-Constrained Motion & Move the block to the target location through the waypoint at $(20,15)$ cm. \\
& \rule{0pt}{18pt}Obstacle Clearance & Move the block to the tray while maintaining at least 10 cm clearance from the obstacle. \\
& \rule{0pt}{18pt}Orientation-Constrained Motion & Move the block 30 cm to the right while maintaining its initial orientation. \\
& \rule{0pt}{18pt}Region-Constrained Motion & Move the block to the target while keeping its trajectory within the designated 30 cm wide corridor. \\
\bottomrule
\end{tabularx}
\end{table*}

\begin{table*}[t]
\centering
\caption{\textbf{Long-Horizon Planning task variants.}
Representative task variants and example instructions for the three families.}
\label{tab:supp_lhp}
\small
\setlength{\tabcolsep}{5pt}
\renewcommand{\arraystretch}{1.13}
\newlength{\lhpfam}\settowidth{\lhpfam}{\textbf{Family}}
\newlength{\lhprest}\setlength{\lhprest}{\dimexpr\textwidth-\lhpfam-2\tabcolsep\relax}
\newcommand{\lhprows}[1]{%
  \begin{tabular}{@{}p{0.27\textwidth}@{\hspace{2\tabcolsep}}p{\dimexpr\lhprest-0.27\textwidth-2\tabcolsep\relax}@{}}#1\end{tabular}}
\begin{tabular}{@{}>{\centering\arraybackslash}m{\lhpfam}@{\hspace{2\tabcolsep}}m{\lhprest}@{}}
\toprule
\textbf{Family} & \lhprows{\textbf{Task Variant} & \textbf{Example Instruction}} \\
\midrule\addlinespace[4pt]
\rotcat{\shortstack[c]{Sequencing\\and Allocation\\Planning}} &
\lhprows{
  Quantitative Ordering & Arrange the blocks of heights 12, 16, and 20 cm from left to right in ascending order. \\[6pt]
  Condition-Based Allocation & Place blocks taller than 18 cm in the left tray and the remaining blocks in the right tray.} \\
\addlinespace[4pt]\midrule\addlinespace[4pt]
\rotcat{\shortstack[c]{Constructive\\Planning}} &
\lhprows{
  Target-Dimension Construction & Stack the blocks to construct a tower with a total height of 40 cm. \\[6pt]
  Relational Construction & Build two towers with heights of 30 cm and 20 cm, respectively, separated by 15 cm.} \\
\addlinespace[4pt]\midrule\addlinespace[4pt]
\rotcat{\shortstack[c]{Feedback-Driven\\Planning}} &
\lhprows{
  Physical-Condition Termination & Add blocks to the stack until its total height reaches at least 40 cm. \\[6pt]
  Quantitative Dependency Chain & Place the first block in the tray, then position the second block 15 cm to the right of the first block's final position.} \\
\addlinespace[4pt]\bottomrule
\end{tabular}
\end{table*}

\section{Data Construction and Annotation}
\label{sup:dataset}

\subsection{Data Format}
\label{sup:data_format}

To support policy training and quantitative physical reasoning, we store each successful demonstration as a sequence of synchronized visual observations, robot states, and actions, together with language instructions and structured geometric annotations. The dataset is exported in LeRobot format, while native HDF5 records preserve simulation states and metadata for reproducibility and replay. Formally, each demonstration is represented as
\begin{equation}
    \mathcal{D} =
    \left(
    \mathcal{T},
    \left\{
    (\mathcal{O}_{s,t}, \mathcal{V}_t, \mathbf{a}_t)
    \right\}_{t=0}^{L-1},
    \mathcal{P}
    \right),
    \label{eq:demo}
\end{equation}
where $L$ denotes the trajectory length, $\mathcal{T}$ is the language instruction, $\mathcal{O}_{s,t}$ and $\mathcal{V}_t$ denote proprioceptive and visual observations, respectively, $\mathbf{a}_t$ represents the robot action, and $\mathcal{P}$ contains geometric annotations and episode metadata.

\noindent\textbf{Proprioceptive State and Actions.}
The robot state comprises seven arm-joint positions, the gripper position, and a 9D end-effector pose representation:
\begin{equation}
    \mathcal{O}_{s,t} =
    \left[
    \mathbf{q}_t^\top,\;
    g_t,\;
    \mathbf{e}_t^\top
    \right]^\top
    \in \mathbb{R}^{17},
    \label{eq:state}
\end{equation}
where $\mathbf{q}_t \in \mathbb{R}^{7}$ denotes the arm-joint configuration, $g_t$ is the gripper position, and $\mathbf{e}_t \in \mathbb{R}^{9}$ encodes the end-effector position and orientation using a 3D translation and 6D rotation representation.

Each action specifies seven joint-position increments and a gripper command:
\begin{equation}
    \mathbf{a}_t =
    \left[
    \Delta\mathbf{q}_t^\top,\;
    u_{g,t}
    \right]^\top
    \in \mathbb{R}^{8},
    \label{eq:action}
\end{equation}
where $\Delta\mathbf{q}_t \in \mathbb{R}^{7}$ denotes the commanded joint displacement and $u_{g,t}\in\{-1,+1\}$ controls gripper closing and opening, respectively. All observations are recorded before the corresponding actions are applied.

\noindent\textbf{Visual Observations.}
\datasetstyle supports multi-view visual observations, including top-mounted, wrist-mounted, left, and right RGB cameras, with optional depth rendering. Each RGB observation has a resolution of $224\times224\times3$. By default, we use two complementary views for VLA training: a top-mounted camera providing a global perspective of the workspace, object configurations, and spatial relationships, and a wrist-mounted camera capturing local object geometry and robot-object interactions during manipulation. The additional left and right camera views, along with depth observations, can be optionally collected to support further investigations into multi-view perception and explicit 3D spatial grounding. All visual observations are synchronized with robot states and actions throughout each recorded trajectory.

\begin{figure*}
    \centering
    \includegraphics[width=\linewidth]{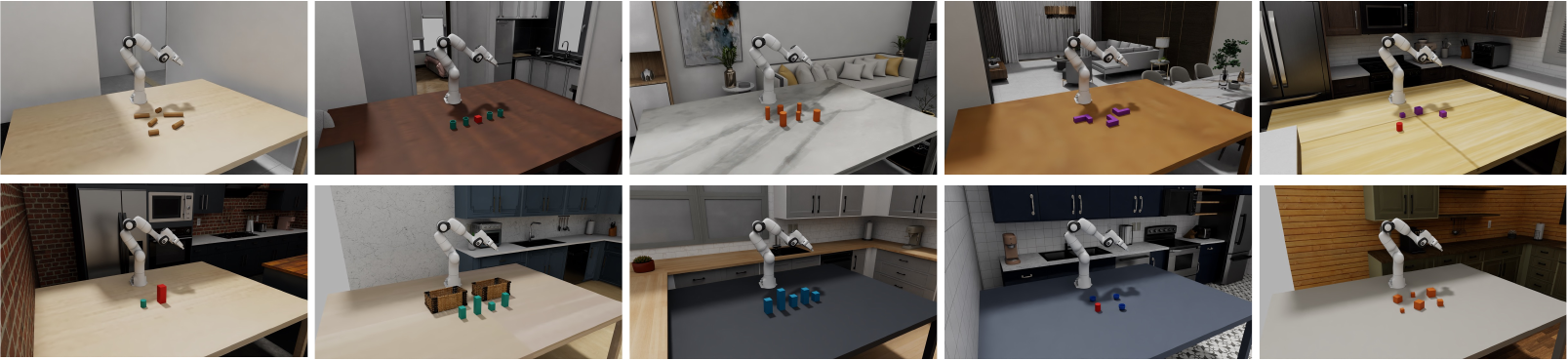}
\caption{
\textbf{Illustrative scenes from the \datasetstyle simulation environment.}
Examples showcasing variations in scene layouts, object configurations, and visual appearances. These scenes are rendered for visualization purposes and are not sampled from the collected dataset.
}

    \label{fig:scene}
\end{figure*}

\noindent\textbf{Scenes.}
We construct diverse simulated environments to support systematic evaluation of quantitative robotic manipulation under varying visual and spatial conditions. As illustrated in Fig.~\ref{fig:scene}, the environments vary in workspace layouts, background appearances, surface materials, textures, and lighting conditions. Within each scene, object identities, dimensions, poses, and spatial arrangements are independently randomized, introducing diverse geometric configurations and visual distractors. These variations aim to reduce reliance on scene-specific visual cues and encourage robust quantitative grounding across different environments. The scenes shown are illustrative renderings rather than actual recorded episodes.

\noindent\textbf{Parametric Object Library.}
We construct a parametric object library comprising geometric primitives and manipulation objects, including rectangular blocks, cubes, cuboids, cylinders, and containers such as trays and baskets. Each object is procedurally generated with configurable geometric and visual properties, including length, width, height, pose, color, and material. We primarily focus on box-shaped objects to ensure reliable grasping and manipulation while supporting systematic variations in physical dimensions. The library provides ground-truth annotations, including 3D bounding boxes, object poses, and geometric attributes, enabling automatic task generation, numerical constraint specification, and quantitative success evaluation.

\subsection{Data Annotation}
\label{sup:annotation}

\noindent\textbf{3D Scene Graphs.}
To support quantitative spatial reasoning, we provide structured 3D scene graph annotations that explicitly represent object geometry and metric spatial relationships. Each scene is modeled as an undirected graph $\mathcal{G}=(\mathcal{V},\mathcal{E})$, where nodes correspond to individual object instances and edges capture pairwise geometric relationships. Each node contains the object category, 3D bounding box, position, orientation, surface area, and volume. Additional physical attributes, such as mass, may also be included when available.

Rather than assigning predefined semantic predicates (e.g., \textit{left of}, \textit{above}, or \textit{on top of}), we represent each edge using numerical geometric attributes. These include relative 3D displacement, center-to-center distance, minimum surface clearance, and relative orientation. To better characterize vertical arrangements and object stacking, we additionally incorporate vertical interval separation, horizontal footprint overlap, and bottom-height differences. These attributes enable spatial relationships to be inferred from geometric measurements while distinguishing differences in object-center heights from actual vertical separation or contact.

\begin{figure*}[t]
    \centering
    \includegraphics[width=\linewidth]{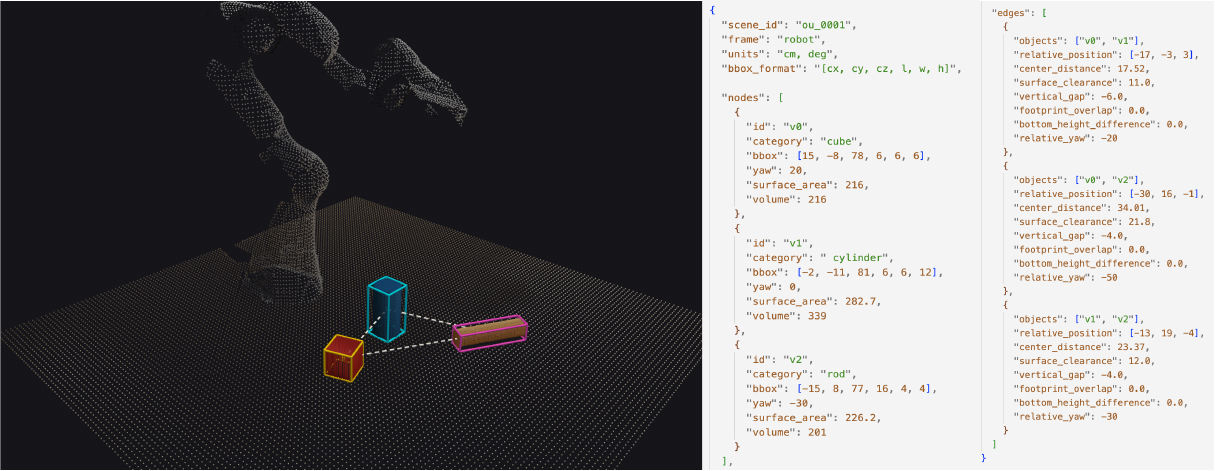}
    \caption{
    \textbf{3D scene graph and point-cloud annotations in \datasetstyle.}
    The left panel visualizes a reconstructed 3D point cloud with object bounding boxes and pairwise connections, while the right panel illustrates the corresponding structured scene graph representation. Object nodes encode geometric properties, whereas undirected edges capture numerical spatial relationships, including relative displacement, distances, orientation differences, and geometric overlap.
    }
    \label{fig:scene_graph}
\end{figure*}

All annotations are automatically derived from privileged simulator states and expressed in a consistent metric coordinate frame. Although edges are undirected, signed attributes are computed using a canonical ordering of object identifiers. This representation provides precise geometric information without manual annotation and supports investigating whether explicit spatial grounding can improve quantitative robotic manipulation. Figure~\ref{fig:scene_graph} illustrates an example scene and its corresponding structured annotations, while Figure~\ref{fig:scene_graph_attributes} summarizes the node and edge attributes.

\begin{figure}[t]
\centering
\footnotesize
\setlength{\tabcolsep}{5pt}
\renewcommand{\arraystretch}{1.15}

\begin{tabularx}{\linewidth}{
    @{}>{\raggedright\arraybackslash}p{0.41\linewidth}X@{}
}
\toprule
\multicolumn{2}{@{}l}{
    \textbf{Node (Object) Attributes $\mathbf{v}_i$}
} \\
\midrule

Object Category
& $\mathrm{category}_i$ \\

3D Bounding Box
& $(x_i,y_i,z_i,l_i,w_i,h_i)$ \\

Orientation
& $(r_i,p_i,\psi_i)$ \\

Surface Area
& $A_i$ \\

Volume
& $V_i$ \\

Physical Properties (Optional)
& $m_i$ (mass) \\

\midrule
\multicolumn{2}{@{}l}{
    \textbf{Edge (Relation) Attributes $\mathbf{e}_{\{i,j\}}$}
} \\
\midrule

Relative Displacement
& $\Delta\mathbf{p}_{ij}=\mathbf{p}_j-\mathbf{p}_i$ \\

Center Distance
& $d_{ij}=\|\Delta\mathbf{p}_{ij}\|_2$ \\

Surface Clearance
& $c_{ij}$ \\

Relative Orientation
& $\Delta\mathbf{R}_{ij}=\mathbf{R}_i^\top\mathbf{R}_j$ \\

Vertical Interval Gap
& $g_{ij}^{z}$ \\

Footprint Overlap
& $o_{ij}^{xy}\in[0,1]$ \\

Bottom-Height Difference
& $\Delta z_{ij}^{\mathrm{bottom}}$ \\

\bottomrule
\end{tabularx}

\caption{
\textbf{Numerical 3D scene graph attributes.}
Nodes describe individual object geometry, while undirected edges encode pairwise metric relationships. Signed edge features follow a canonical ordering of object identifiers.
}
\label{fig:scene_graph_attributes}
\end{figure}

\noindent\textbf{Point Cloud Annotations.}
In addition to structured scene graphs, we provide 3D point-cloud representations to capture detailed object surfaces and scene geometry. Point clouds can be obtained directly from simulator geometry or reconstructed from depth observations through camera back-projection using calibrated camera intrinsics and extrinsics. When multiple camera views are available, their observations can be transformed into a common world coordinate frame to obtain a more complete scene representation.

Using object instance identifiers, the scene-level point cloud can be decomposed into object-centric point clouds, with each point set associated with its corresponding scene graph node. This association connects fine-grained surface geometry with object attributes and pairwise spatial relationships. While point clouds provide detailed geometric observations, scene graphs explicitly encode quantitative properties and relational structure. Together, these complementary representations enable systematic investigations into the contribution of dense geometric information and structured spatial grounding to quantitative robotic manipulation.

\subsection{Data Diversity}

We employ full scene randomization ($\alpha=1$) as the primary evaluation setting to assess the generalization capabilities of VLA models under diverse spatial, geometric, and visual conditions. Existing benchmarks, such as LIBERO~\cite{liu2023libero}, introduce variations in objects, layouts, and task objectives, but typically maintain relatively consistent visual and camera configurations during evaluation. LIBERO-Plus~\cite{fei25libero-plus} further reveals substantial performance degradation when camera viewpoints and robot initial states are perturbed. Similarly, despite the large-scale demonstrations and environmental diversity provided by RoboSPA, its reported evaluation primarily considers clean scenes with a single embodiment. In contrast, \datasetstyle incorporates systematic variations in object geometry, physical dimensions, spatial arrangements, camera viewpoints, lighting, and numerical constraints. Evaluating under full randomization therefore provides a more challenging setting for examining the robustness of quantitative physical understanding and manipulation across diverse configurations. As further demonstrated by our scene diversity ablation (Fig.~\ref{fig:diversity}), performance improves considerably under reduced randomization, suggesting that the low success rates in the main benchmark primarily reflect the difficulty of generalizing learned manipulation skills rather than an inherent lack of task learnability.

\section{Training and Evaluation Details}
\label{sec:supp_implementation}

\subsection{Training Configurations}
For each task family, we use 4,000 demonstration trajectories for training. All baseline models are initialized from their officially released pretrained weights and fully fine-tuned on \datasetstyle using the same training data but model-specific optimization schedules. Specifically, GR00T N1.7 and $\pi_{0.5}$ are trained for 10,000 optimization steps with a batch size of 128, while OpenVLA is trained for 50,000 steps with a batch size of 128. SpatialVLA and FALCON are trained with a batch size of 256 for 50 and 10 epochs, respectively. For Spatial Forcing with $\pi_{0.5}$, we use a batch size of 128 and a maximum of 10,000 optimization steps. All experiments are conducted on eight NVIDIA A100 GPUs with 40 GB of memory each.

\subsection{Evaluation Protocol}
For each task family, we generate 50 held-out episodes with diverse object configurations and numerical constraints, ensuring no overlap with the training set. Each model is evaluated with a single rollout per episode, yielding 50 evaluation rollouts per task family. Performance is reported as the average success rate across episodes.

\section{Failure Description}
\label{sup:failure}

To better understand the limitations of existing models in numerically grounded robotic manipulation, we conduct a fine-grained failure analysis across the three core capabilities of \datasetstyle. We categorize failures
according to whether they arise from incorrect target identification, inaccurate spatial control, or unsuccessful multi-step execution.

\paragraph{Spatial Understanding.}
We identify three primary failure types:
\begin{itemize}
    \item \textbf{Target Grounding Error:} The model selects or attempts to manipulate an incorrect object that does not satisfy the specified numerical or geometric constraints.

    \item \textbf{Manipulation Execution Error:} The model selects the correct target but fails
    to successfully execute the required grasp or pick action.

    \item \textbf{Action Stagnation:} The model produces repetitive, wandering, or non-progressing gripper movements without committing to a meaningful target interaction.
\end{itemize}

\paragraph{Spatial Control.}
We identify three primary failure types:
\begin{itemize}
    \item \textbf{Target Grounding Error:} The model manipulates an incorrect target or misinterprets the specified reference frame, spatial axis, or direction.

    \item \textbf{Metric Control Error:} The model performs the intended manipulation but fails to achieve the specified numerical displacement, rotation, or target pose.

    \item \textbf{Manipulation Execution Error:} The model fails to physically execute the intended manipulation due to unsuccessful grasping, slipping, dropping, or ineffective object movement.
\end{itemize}

\paragraph{Long-Horizon Planning.}
We identify four primary failure types:
\begin{itemize}
    \item \textbf{Target Grounding Error:} The model incorrectly identifies, compares, or selects objects according to their physical measurements or numerical constraints.

    \item \textbf{Temporal Order Error:} The model fails to determine or follow an appropriate action sequence, resulting in incorrect object ordering, allocation, or quantitative structure construction.

    \item \textbf{Manipulation Execution Error:} The model fails to physically execute the intended manipulation due to unsuccessful grasping, slipping, dropping, or ineffective object movement.

    \item \textbf{Metric Control Error:} The model performs the intended manipulation but fails to achieve the specified numerical displacement, rotation, or target pose.
    
\end{itemize}



\begin{table}[t]
\centering
\caption{
\textbf{Impact of Spatial and Physical Grounding on VLA Models.}
Success rates (\%) across three core capabilities under
different grounding strategies. Higher is better ($\uparrow$).
}
\label{tab:supp_grounding}

\small
\setlength{\tabcolsep}{5pt}
\renewcommand{\arraystretch}{1.10}

\begin{tabularx}{\columnwidth}{@{}Xcc@{}}
\toprule
\textbf{Grounding Strategy}
& $\boldsymbol{\pi_{0.5}}$
& \textbf{MolmoAct2} \\
\midrule

\multicolumn{3}{@{}l}{\textbf{Spatial Understanding}} \\
Original
& 2.0 & 8.0 \\
Visual Prompting
& 10.0 & 10.0 \\
3D Scene Graph Text
& 22.0 & 28.0 \\
3D Scene Graph Grounding
& \textbf{24.0} & \textbf{30} \\

\midrule
\multicolumn{3}{@{}l}{\textbf{Spatial Control}} \\
Original
& 3.0 & 4.0 \\
Visual Prompting
& 13.0 & 5.0 \\
3D Scene Graph Text
& 18.0 & 26.0 \\
3D Scene Graph Grounding
& \textbf{23.0} & \textbf{28} \\

\midrule
\multicolumn{3}{@{}l}{\textbf{Long-Horizon Planning}} \\
Original
& 1.0 & 1.0 \\
Visual Prompting
& 9.0 & 2.0 \\
3D Scene Graph Text
& 10.0 & 17.0 \\
3D Scene Graph Grounding
& \textbf{12.0} & \textbf{18} \\

\bottomrule
\end{tabularx}
\end{table}

\section{Additional Analyses}
\label{sec:supp_additional}

\subsection{Impact of Spatial and Physical Grounding}
\label{sup:spatial_grounding}

To further investigate the generalizability of explicit spatial and physical grounding, we extend the main-paper ablation on $\pi_{0.5}$ to MolmoAct2. We consider four settings: \textit{(1) Original}, using standard observations and language instructions; \textit{(2) Visual Prompting}, introducing explicit geometric cues into visual observations; \textit{(3) 3D Scene Graph Text}, incorporating structured object attributes and metric spatial relationships directly into the language instruction; and \textit{(4) 3D Scene Graph Grounding}, incorporating structured scene graph representations into the robot proprioception embedding through feature concatenation. For each of the three core capabilities, we randomly sample 100 demonstration episodes for fine-tuning and evaluate on 100 independent, held-out, in-distribution episodes. Each model is independently fine-tuned under the four settings using identical training episodes and evaluation configurations to ensure a controlled comparison. The evaluation episodes follow the same distributions of object configurations, numerical constraints, and environmental variations as the training data, without overlapping with the training set. We report the success rate ($\mathcal{SR}$) for each capability, macro-averaged across its three constituent task families. This protocol enables a controlled assessment of different grounding strategies across VLA architectures. We hypothesize that current VLA policies struggle with quantitative manipulation partly because they cannot reliably infer precise object geometry and metric spatial relationships from visual observations alone. Such limitations may propagate into inaccurate object selection, spatial control, and multi-step planning. As shown in Table~\ref{tab:supp_grounding}, providing explicit geometric information substantially improves performance across both $\pi_{0.5}$ and MolmoAct2. In particular, 3D Scene Graph Text consistently outperforms the original and visual prompting settings, highlighting the benefits of directly providing structured geometric descriptions. Further improvements are observed with 3D Scene Graph Grounding, where $\pi_{0.5}$ achieves success rates of 24.0\%, 23.0\%, and 12.0\% in Spatial Understanding, Spatial Control, and Long-Horizon Planning, respectively. Similarly, MolmoAct2 achieves 30.0\%, 28.0\%, and 18.0\%, corresponding to improvements of 22, 24, and 17 percentage points over its original setting. Nevertheless, embedding-level grounding provides relatively modest additional gains over textual scene graphs, suggesting that access to accurate geometric information is particularly beneficial, while more effective integration of structured spatial representations remains an important research direction. Overall, these findings support the hypothesis that limitations in geometric perception and representation contribute to the difficulty of quantitative robotic manipulation and motivate future VLA architectures with stronger spatial reasoning and structured geometric conditioning.

\subsection{Extended Evaluation on Recent Policies}
\label{sup:extended_models}

To further assess the quantitative manipulation capabilities of recent robotic policies, we extend our evaluation to four additional models: MolmoAct2~\cite{fang2026molmoact2}, Cosmos Policy~\cite{kim2026cosmos}, PiRL, and LaWAM. These approaches represent complementary directions in embodied reasoning, world-model-based control, and reinforcement learning. As reported in Table~\ref{tab:supp_extended_models}, MolmoAct2 achieves the highest overall success rate of 4.22\%, outperforming the other three additional models. Notably, MolmoAct2 also surpasses SpatialVLA, the strongest geometry-specialized model in our primary evaluation (3.6\%), suggesting that recent advances in action reasoning may provide benefits for quantitative manipulation beyond explicitly geometry-oriented architectures. However, the improvement remains modest, and absolute performance is still low, particularly on tasks requiring precise metric control and multi-step execution. Cosmos Policy, LaWAM, and PiRL achieve overall success rates of 1.33\%, 1.11\%, and 0.67\%, respectively. Furthermore, all four models exhibit extremely limited performance in Long-Horizon Planning, with MolmoAct2 achieving only 2.0\% on Sequencing and Allocation Planning and no successful episodes on the remaining planning tasks. These findings indicate that, despite recent architectural advances, reliable numerical grounding and quantitative long-horizon manipulation remain significant challenges for current robotic policies.

\begin{table}[t]
\centering
\caption{
\textbf{Extended evaluation of recent robotic policies on \datasetstyle.}
Task success rates (\%) across nine task families.
The overall score is the macro-average across all families.
Best and second-best results are highlighted in
\textbf{bold} and \underline{underline}, respectively.
}
\label{tab:supp_extended_models}

\setlength{\tabcolsep}{4pt}
\renewcommand{\arraystretch}{1.08}
\small

\resizebox{\columnwidth}{!}{%
\begin{tabular}{@{}lcccc@{}}
\toprule

\textbf{Task}
& \textbf{MolmoAct2}
& \textbf{\shortstack{Cosmos\\Policy}}
& \textbf{PiRL}
& \textbf{LaWAM} \\

\midrule

\rowcolor{groupblue}
\multicolumn{5}{l}{\textbf{Spatial Understanding}} \\

Object Understanding
& \textbf{8.0} & \underline{4.0} & 2.0 & 2.0 \\

Relational Understanding
& \textbf{8.0} & \underline{2.0} & 0.0 & \underline{2.0} \\

Quantitative Constraint Grounding
& \textbf{6.0} & \underline{2.0} & \underline{2.0} & \underline{2.0} \\

\midrule

\rowcolor{groupblue}
\multicolumn{5}{l}{\textbf{Spatial Control}} \\

Spatial Transformation
& \textbf{6.0} & \underline{2.0} & \underline{2.0} & \underline{2.0} \\

Target Placement
& \textbf{4.0} & \underline{2.0} & 0.0 & \underline{2.0} \\

Constrained Motion
& \textbf{4.0} & 0.0 & 0.0 & 0.0 \\

\midrule

\rowcolor{groupblue}
\multicolumn{5}{l}{\textbf{Long-Horizon Planning}} \\

Sequencing and Allocation Planning
& \textbf{2.0} & 0.0 & 0.0 & 0.0 \\

Constructive Planning
& 0.0 & 0.0 & 0.0 & 0.0 \\

Feedback-Driven Planning
& 0.0 & 0.0 & 0.0 & 0.0 \\

\midrule

\textbf{Overall Average}
& \textbf{4.22}
& \underline{1.33}
& 0.67
& 1.11 \\

\bottomrule
\end{tabular}%
}
\end{table}

\begin{figure}[!t]
    \centering
    \includegraphics[width=\linewidth]{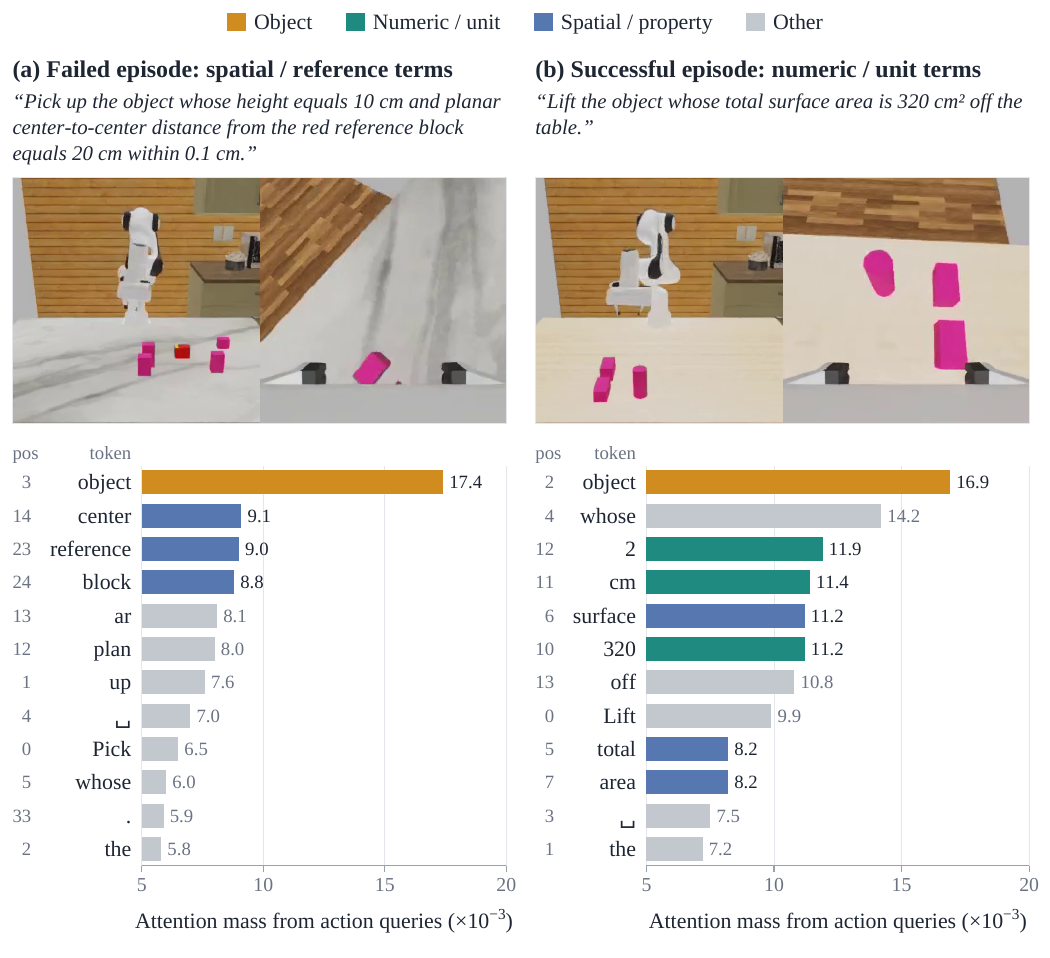}
    \caption{
    Qualitative comparison of instruction-token attention in failed (left) and successful (right) GAM episodes. Both episodes assign high attention to object-related tokens. The successful episode additionally exhibits strong attention to quantitative constraints (e.g., ``320'', ``cm'', and ``2''), whereas the failed episode emphasizes spatial and reference-related terms. Colors indicate different semantic categories of instruction tokens.
    }
    \label{fig:inst}
\end{figure}

\subsection{Instruction Attention Analysis}
To better understand VLA failures in quantitative manipulation, we examine how GAM's action queries attend to individual instruction tokens. As shown in Fig.~\ref{fig:inst}, both successful and failed episodes exhibit strong attention to the ``object'' token, suggesting that object-related information remains prominent during action generation. However, their attention patterns differ notably in how they emphasize quantitative information. The successful episode exhibits stronger attention to numerical values and measurement units (e.g., ``320'', ``cm'', and ``2''), whereas failed episode primarily emphasizes spatial and reference-related terms (e.g., ``center'', ``reference'', and ``block''). This contrast suggests that attending to object-related information alone may be insufficient for quantitative manipulation; effective grounding of numerical constraints may also be important. Consistent with this observation, our spatial information ablation demonstrates that incorporating explicit 3D geometric information improves task success. While attention patterns do not establish causality, these findings offer qualitative insight into the role of quantitative instruction grounding in VLA performance.


\newlength{\qualImgHeight}
\setlength{\qualImgHeight}{3.0cm}

\newlength{\qualPointWidth}
\setlength{\qualPointWidth}{%
    \dimexpr 4\qualImgHeight/3\relax
}

\newlength{\qualImgGap}
\setlength{\qualImgGap}{2pt}


\newcommand{\qualPlaceholder}[2]{%
    \fbox{%
        \parbox[c][%
            \dimexpr#2-2\fboxsep-2\fboxrule\relax
        ][c]{%
            \dimexpr#1-2\fboxsep-2\fboxrule\relax
        }{\null}%
    }%
}


\newcommand{\qualImage}[3]{%
    \if\relax\detokenize{#1}\relax
        \qualPlaceholder{#2}{#3}%
    \else
        \IfFileExists{#1}{%
            \includegraphics[
                width=#2,
                height=#3,
                keepaspectratio
            ]{#1}%
        }{%
            \qualPlaceholder{#2}{#3}%
        }%
    \fi
}


\newcommand{\qualDemo}[3]{%
\begin{minipage}[c]{\linewidth}
    \centering

    \mbox{%
        \qualImage{#1}{\qualImgHeight}{\qualImgHeight}%
        \hspace{\qualImgGap}%
        \qualImage{#2}{\qualPointWidth}{\qualImgHeight}%
    }%

    \par\vspace{2pt}
    \parbox{0.98\linewidth}{%
        \centering
        \scriptsize\textit{#3}%
    }%
\end{minipage}%
}


\begin{table*}[t]
\centering
\caption{
\textbf{Qualitative demonstrations of Spatial Understanding.}
Two representative examples are provided for each task
family, with corresponding visual observations and
language instructions.
}
\label{tab:qual_su}

\setlength{\tabcolsep}{5pt}
\renewcommand{\arraystretch}{1.25}
\small

\begin{tabularx}{\textwidth}{
@{}
>{\raggedright\arraybackslash}p{0.18\textwidth}
>{\centering\arraybackslash}X
>{\centering\arraybackslash}X
@{}
}
\toprule
\textbf{Task} &
\textbf{Demonstration 1} &
\textbf{Demonstration 2} \\
\midrule

\textbf{Object Understanding}
&
\qualDemo{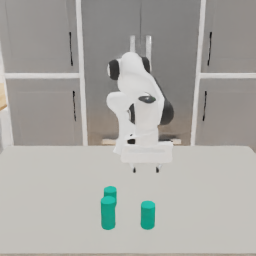}{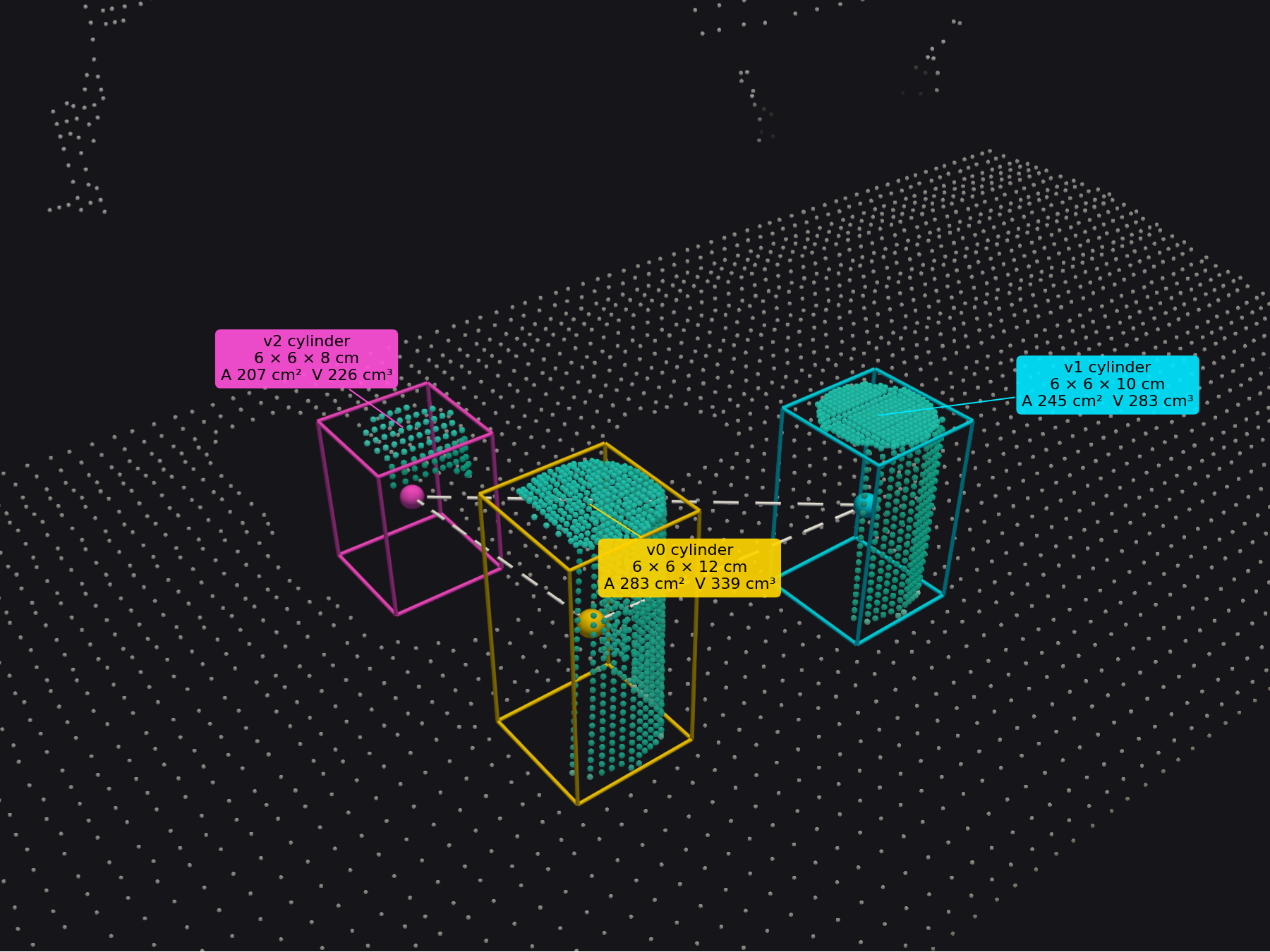}{
Pick up the object that is 10 cm tall.
}
&
\qualDemo{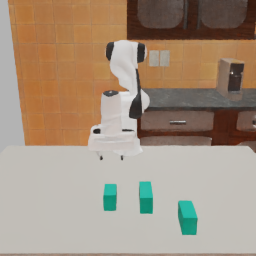}{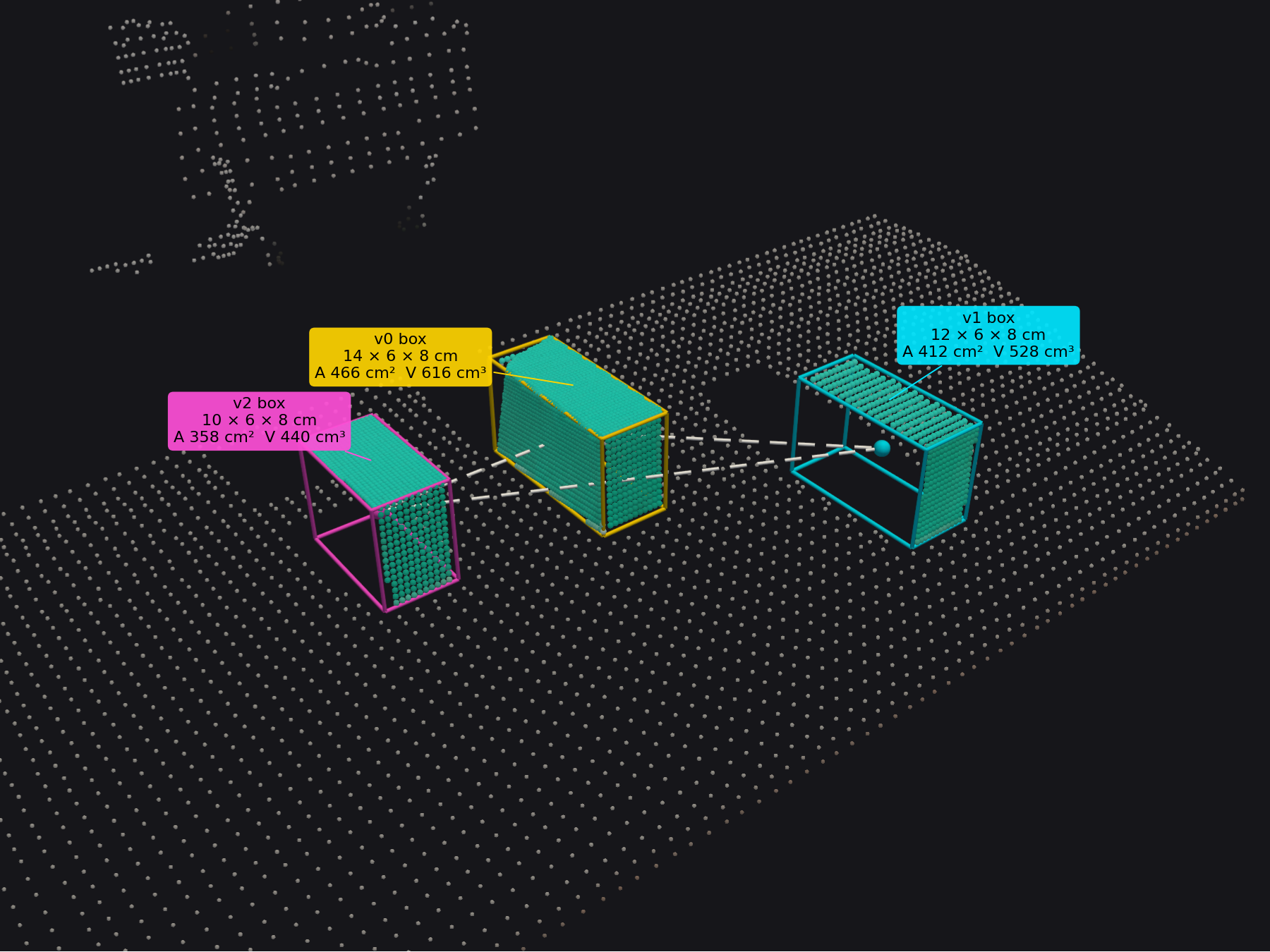}{
Pick up the 10 cm long box.
}
\\
\midrule

\textbf{Relational Understanding}
&
\qualDemo{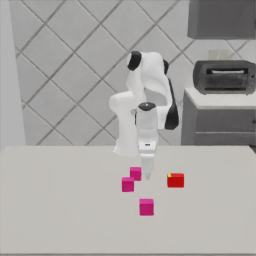}{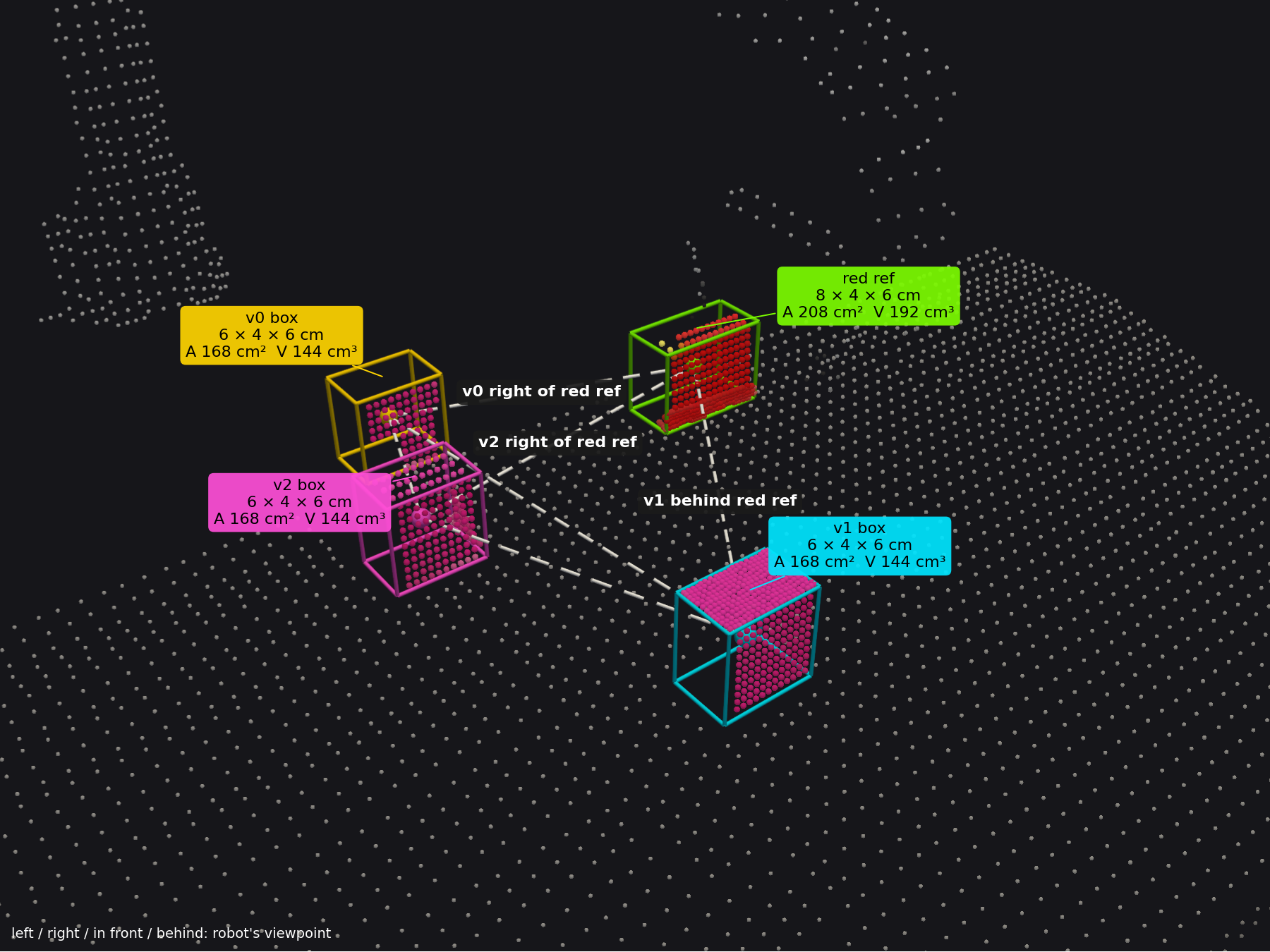}{
Pick up the object 16 cm right of the red block, measured center-to-center.
}
&
\qualDemo{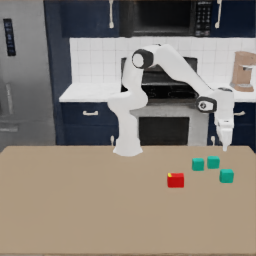}{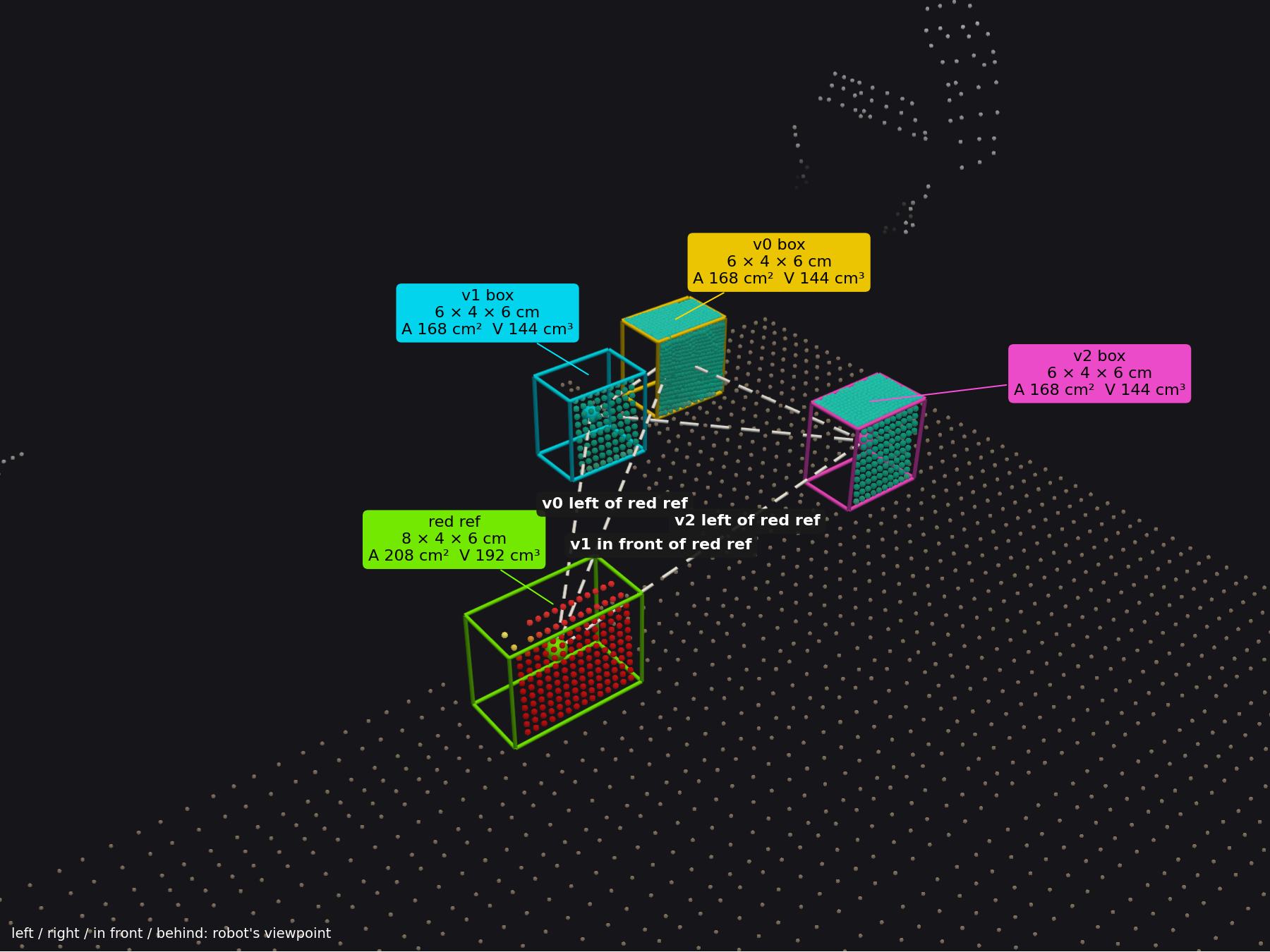}{
Pick up the object with a 20 cm surface gap from the red block.
}
\\
\midrule

\textbf{Quantitative Constraint Grounding}
&
\qualDemo{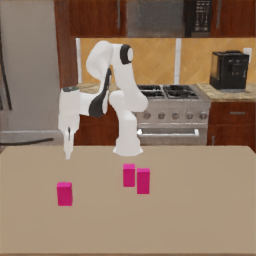}{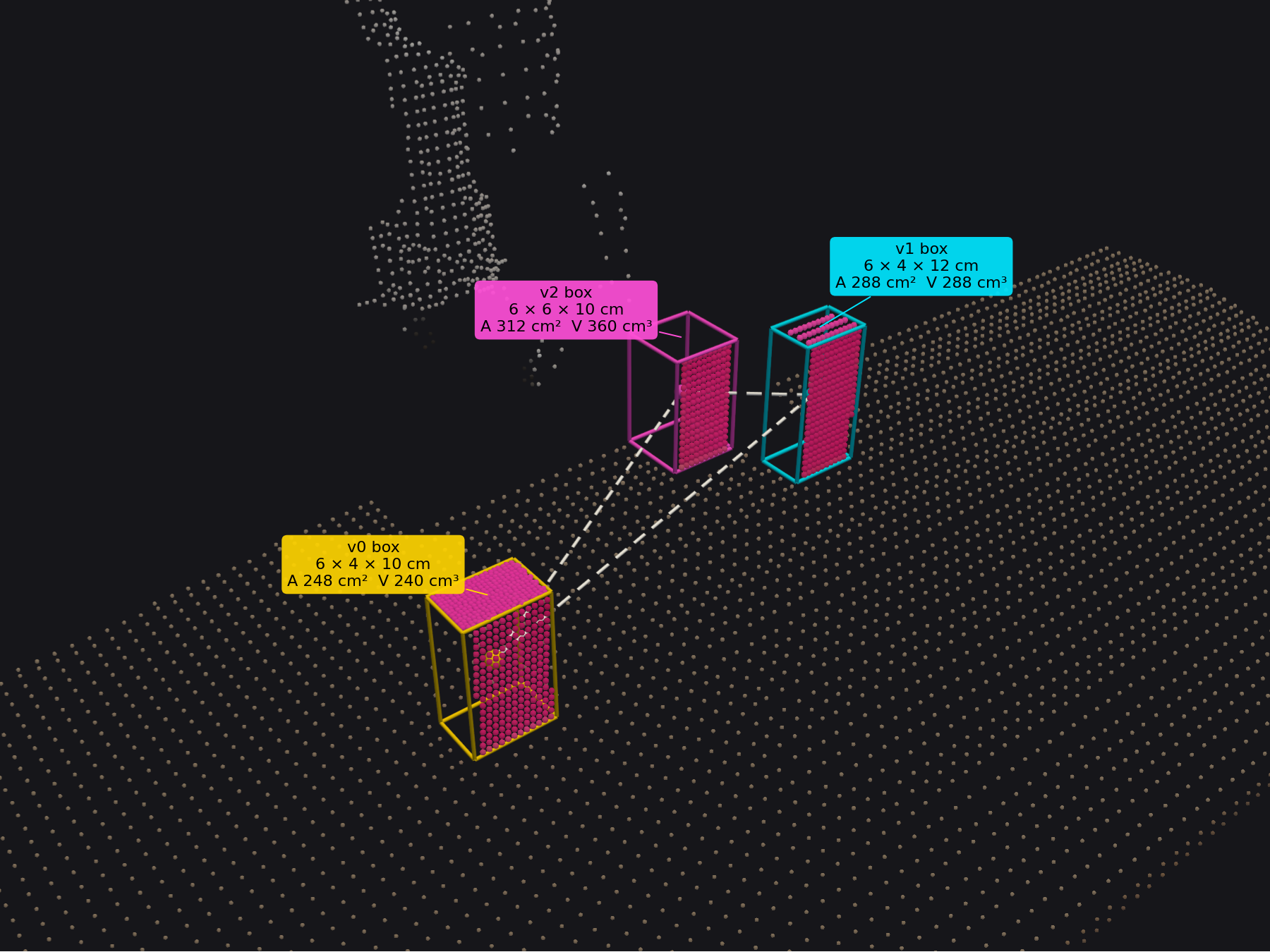}{
Pick up the object that is 10 cm tall and 4 cm wide.
}
&
\qualDemo{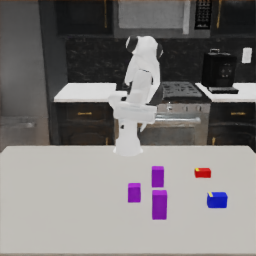}{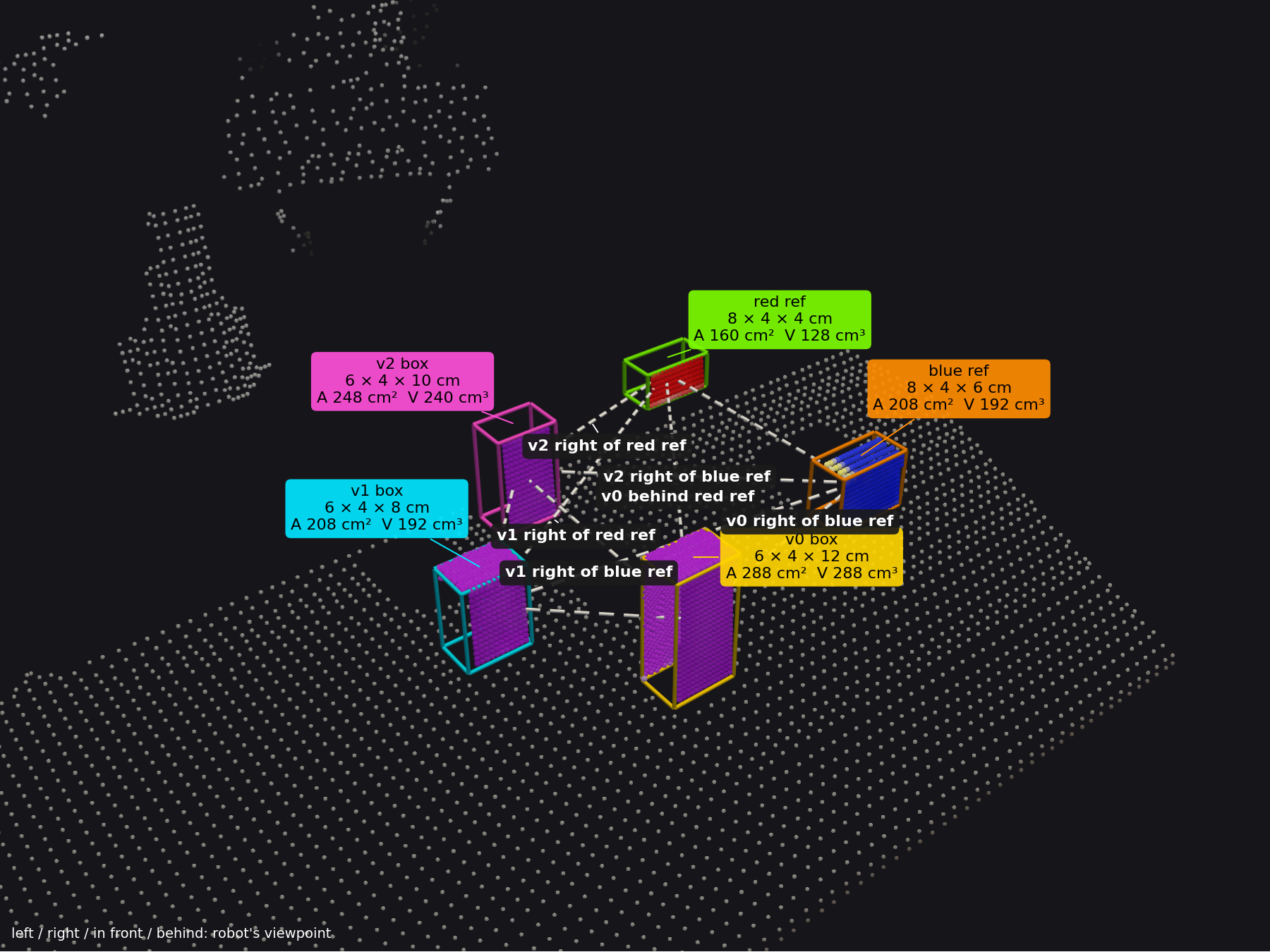}{
Pick up the object as tall as the red and blue blocks combined.
}
\\

\bottomrule
\end{tabularx}
\end{table*}


\begin{table*}[t]
\centering
\caption{
\textbf{Qualitative demonstrations of Spatial Control.}
Two representative examples are provided for each task
family, illustrating quantitative manipulation objectives
and their corresponding visual observations.
}
\label{tab:qual_sc}

\setlength{\tabcolsep}{5pt}
\renewcommand{\arraystretch}{1.25}
\small

\begin{tabularx}{\textwidth}{
@{}
>{\raggedright\arraybackslash}p{0.18\textwidth}
>{\centering\arraybackslash}X
>{\centering\arraybackslash}X
@{}
}
\toprule
\textbf{Task} &
\textbf{Demonstration 1} &
\textbf{Demonstration 2} \\
\midrule

\textbf{Spatial Transformation}
&
\qualDemo{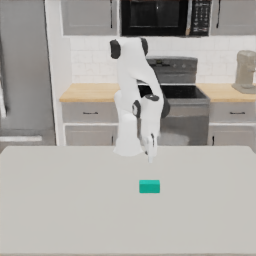}{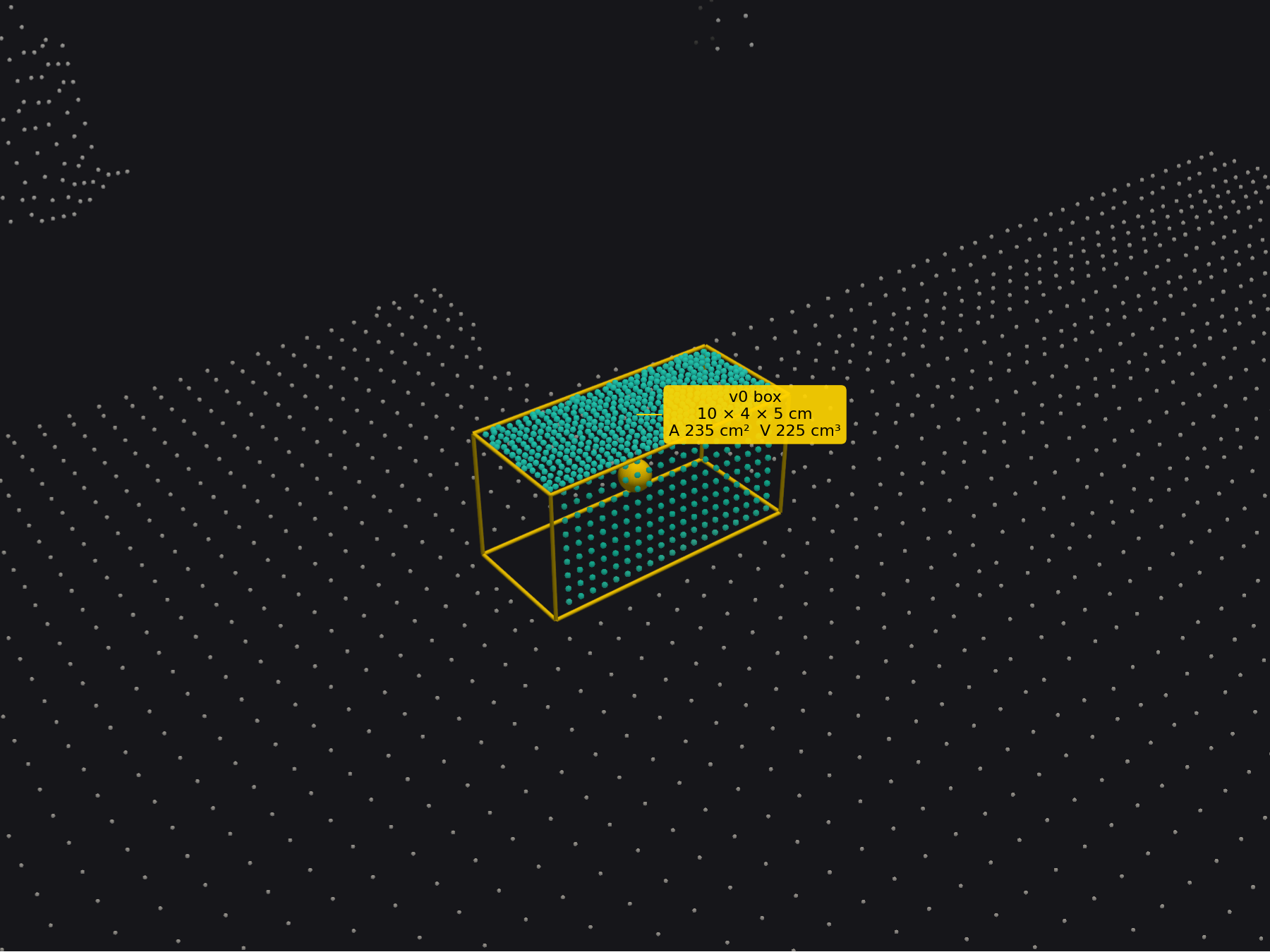}{
Move the teal block 10 cm right from its initial position.
}
&
\qualDemo{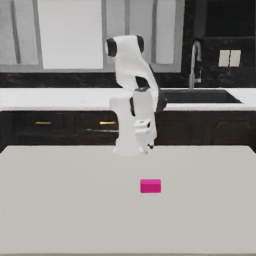}{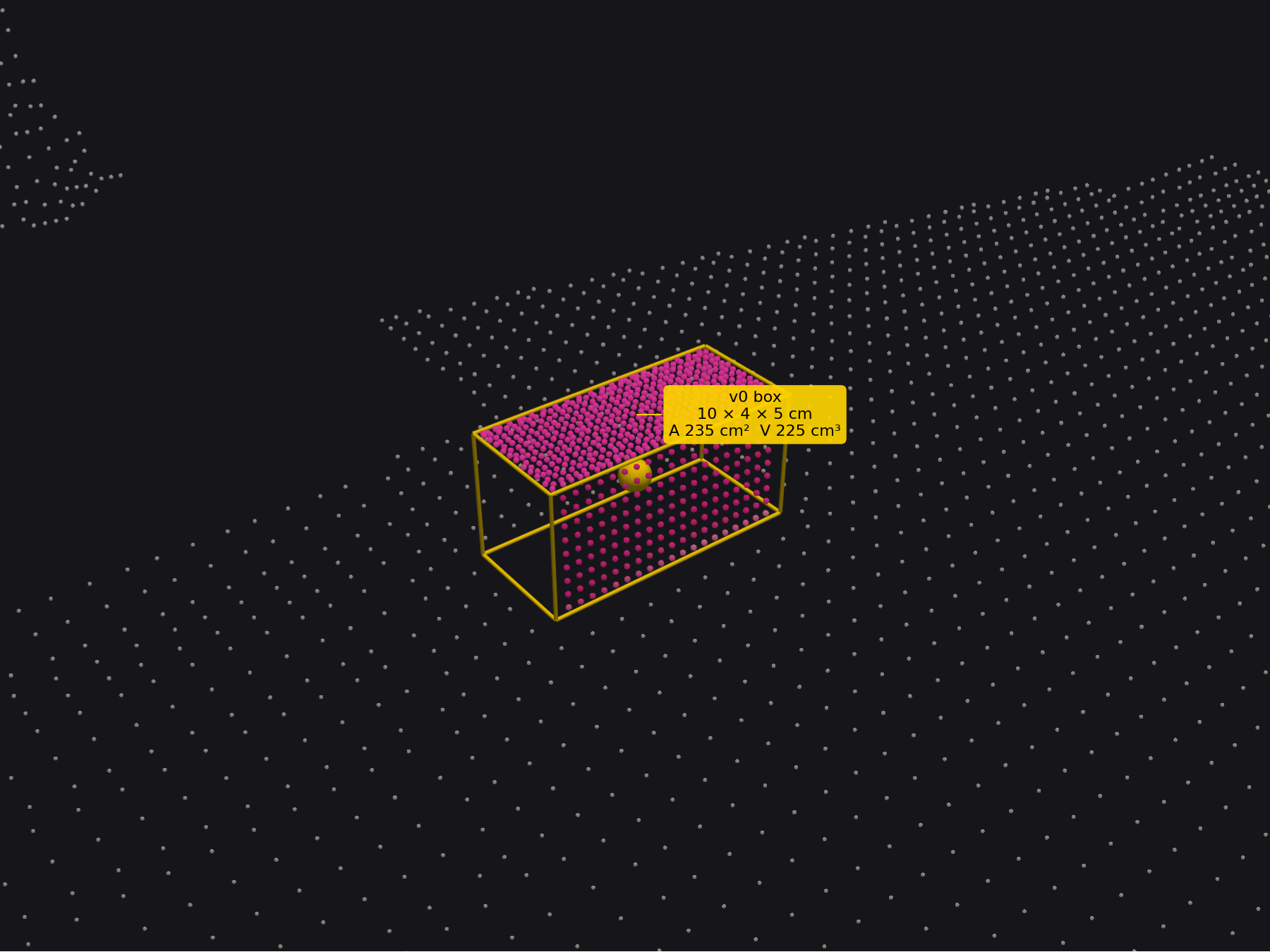}{
Rotate the pink block 45 degrees counterclockwise about its center.
}
\\
\midrule

\textbf{Target Placement}
&
\qualDemo{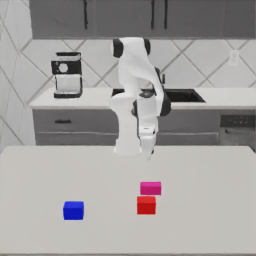}{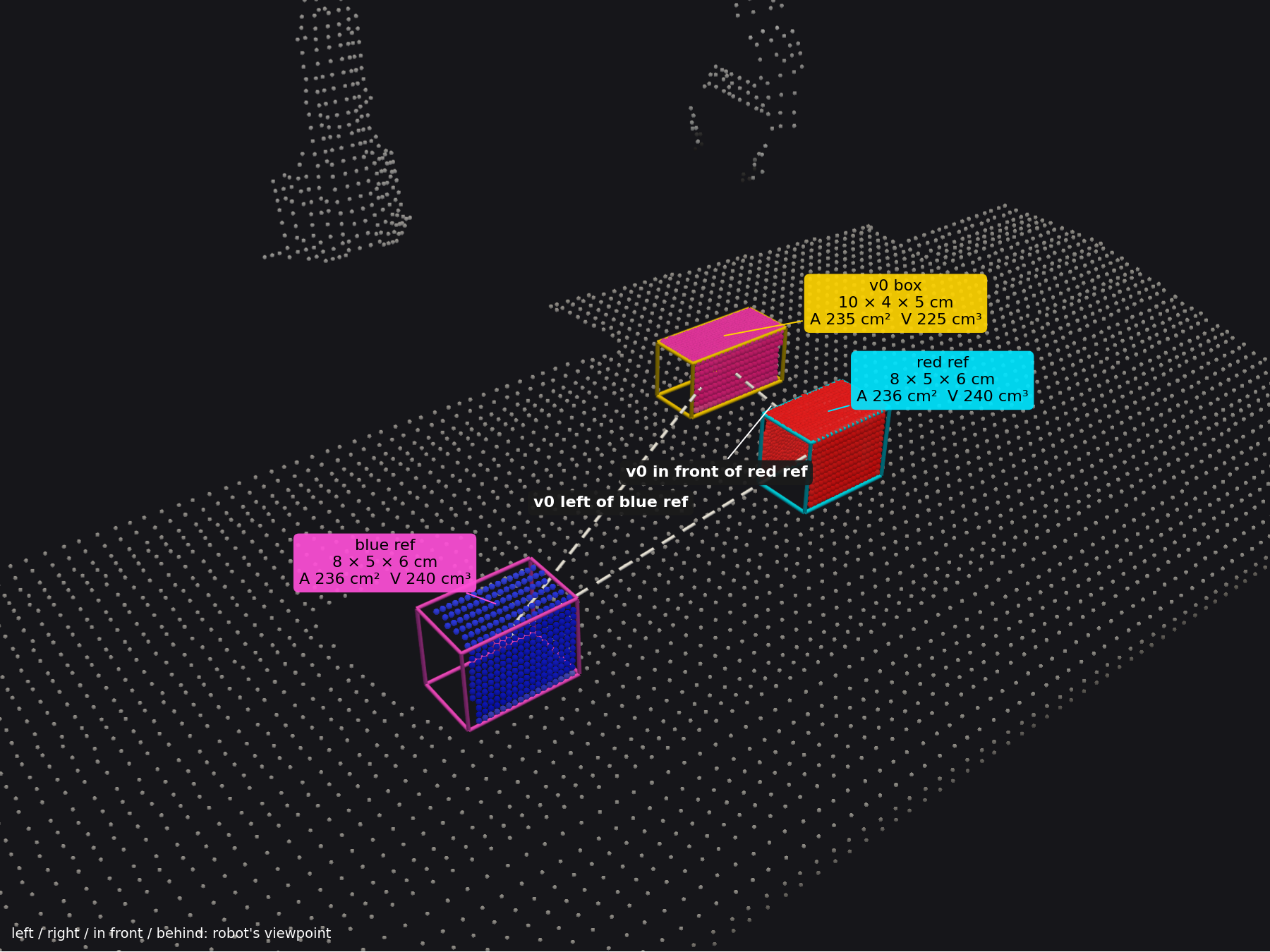}{
Place the pink block 14 cm right of red and 12 cm behind blue, center-to-center.
}
&
\qualDemo{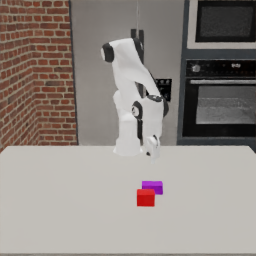}{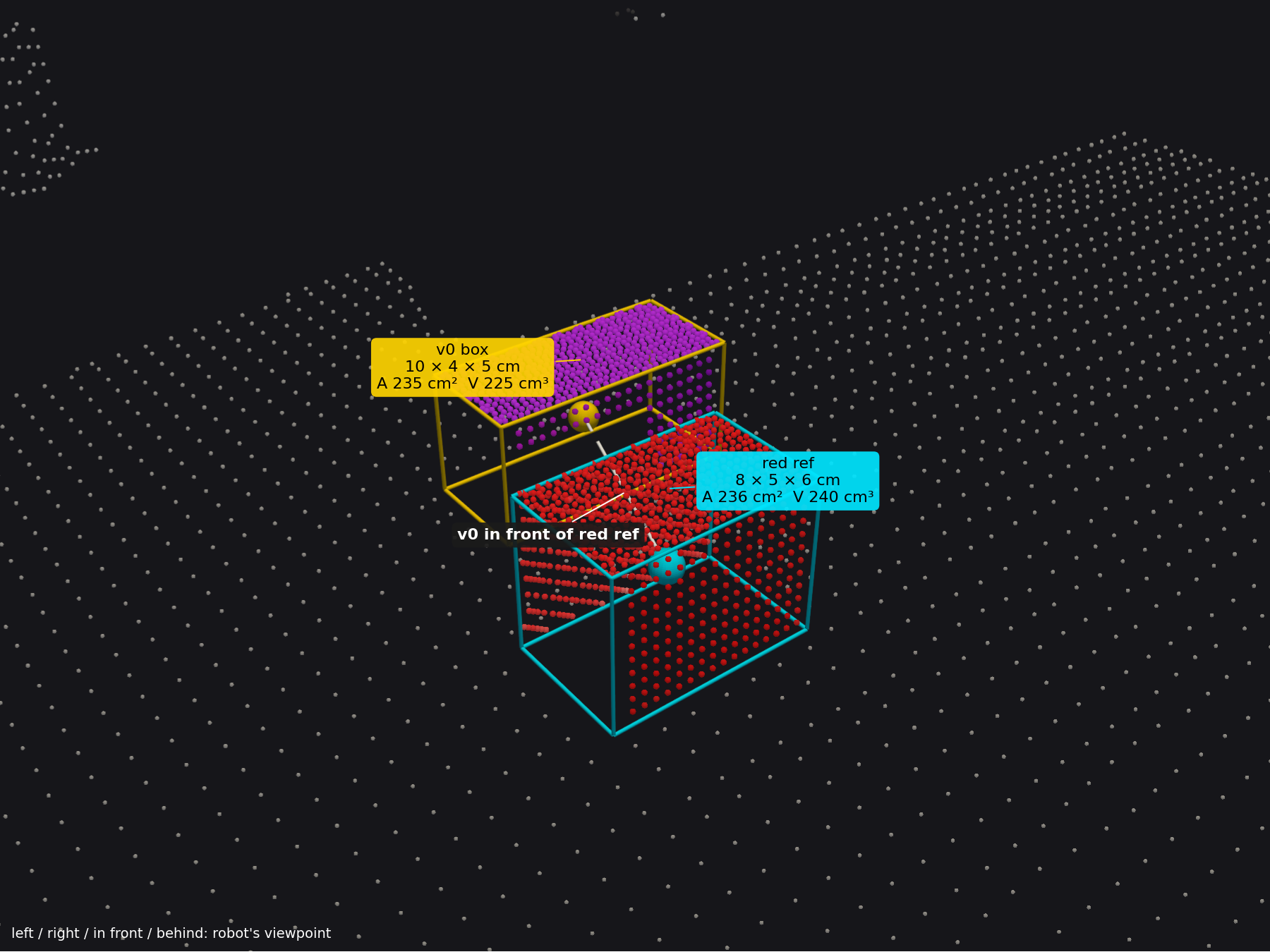}{
Place the purple block right of red with a 6 cm surface gap and aligned centers.
}
\\
\midrule

\textbf{Constrained Motion}
&
\qualDemo{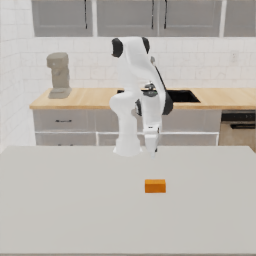}{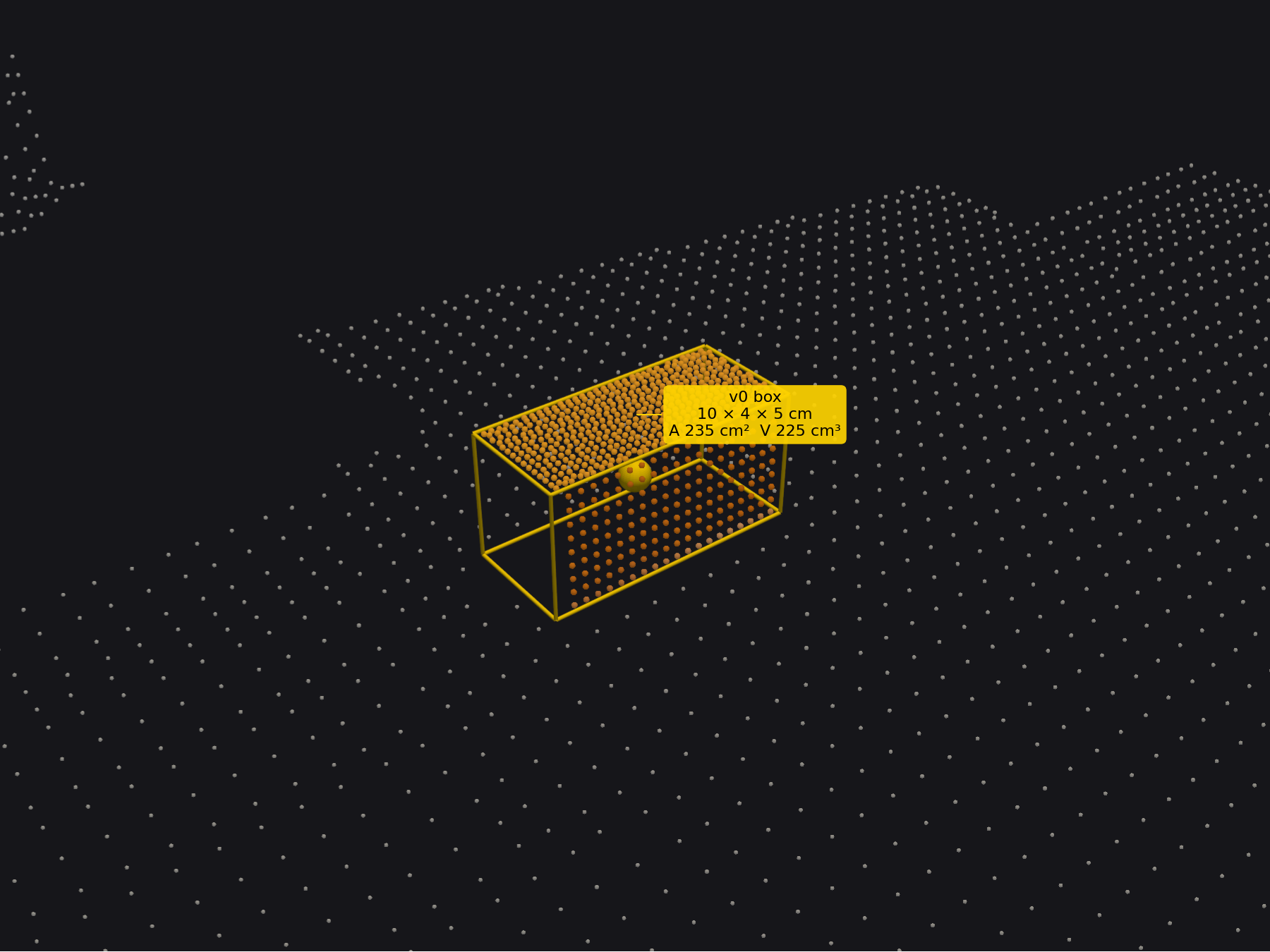}{
Move the orange block 10 cm forward, then 10 cm right, maintaining 15 cm height at each waypoint.
}
&
\qualDemo{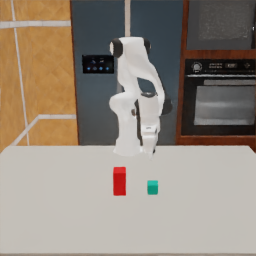}{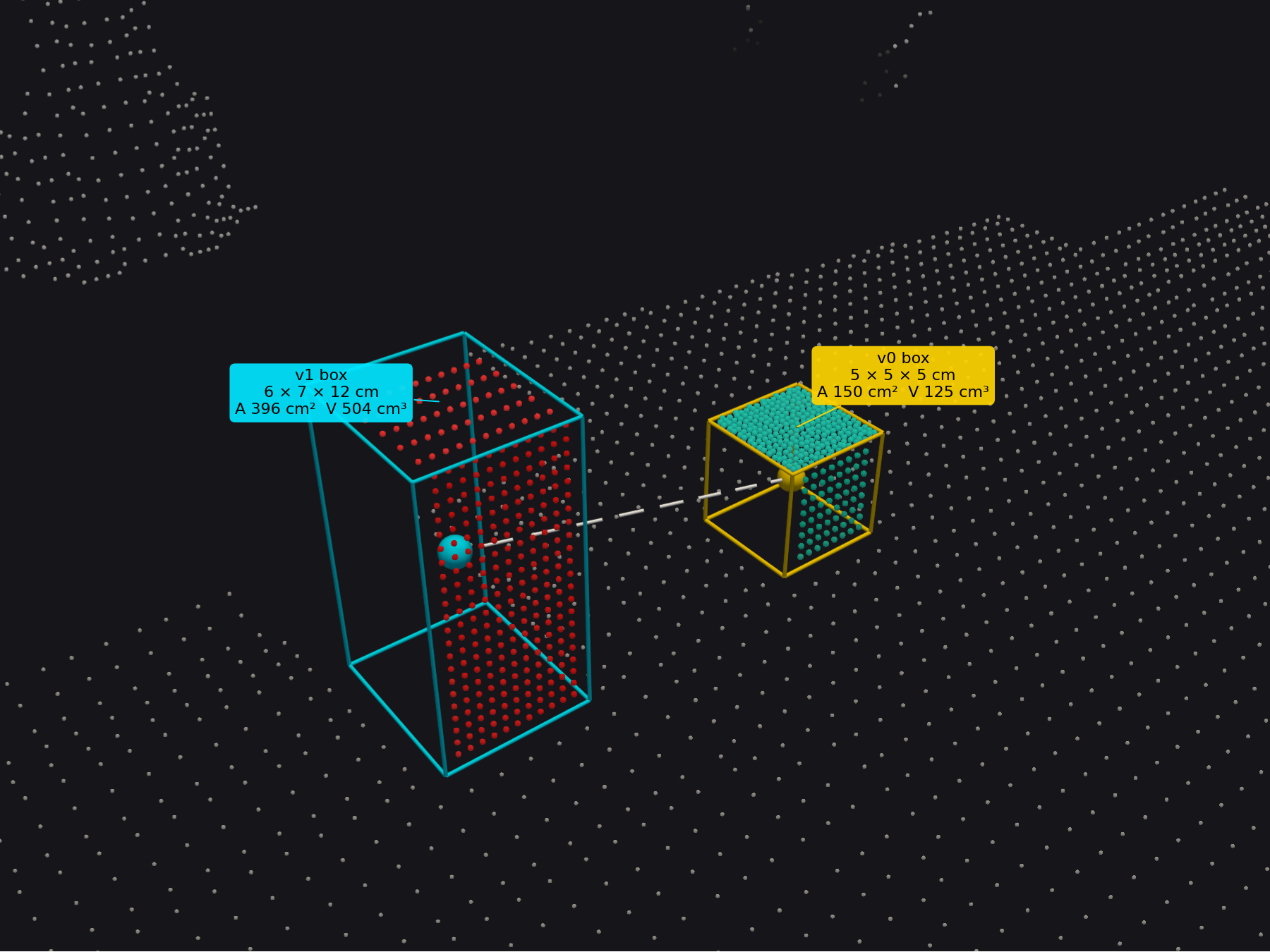}{
Move the teal block 32 cm right, maintaining at least 5 cm clearance from the red obstacle.
}
\\

\bottomrule
\end{tabularx}
\end{table*}


\begin{table*}[t]
\centering
\caption{
\textbf{Qualitative demonstrations of Long-Horizon Planning.}
Two representative examples are provided for each task
family, illustrating quantitative multi-step manipulation
objectives and corresponding visual observations.
}
\label{tab:qual_lhp}

\setlength{\tabcolsep}{5pt}
\renewcommand{\arraystretch}{1.25}
\small

\begin{tabularx}{\textwidth}{
@{}
>{\raggedright\arraybackslash}p{0.18\textwidth}
>{\centering\arraybackslash}X
>{\centering\arraybackslash}X
@{}
}
\toprule
\textbf{Task} &
\textbf{Demonstration 1} &
\textbf{Demonstration 2} \\
\midrule

\textbf{Sequencing and Allocation Planning}
&
\qualDemo{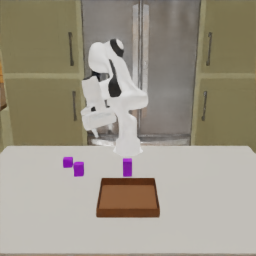}{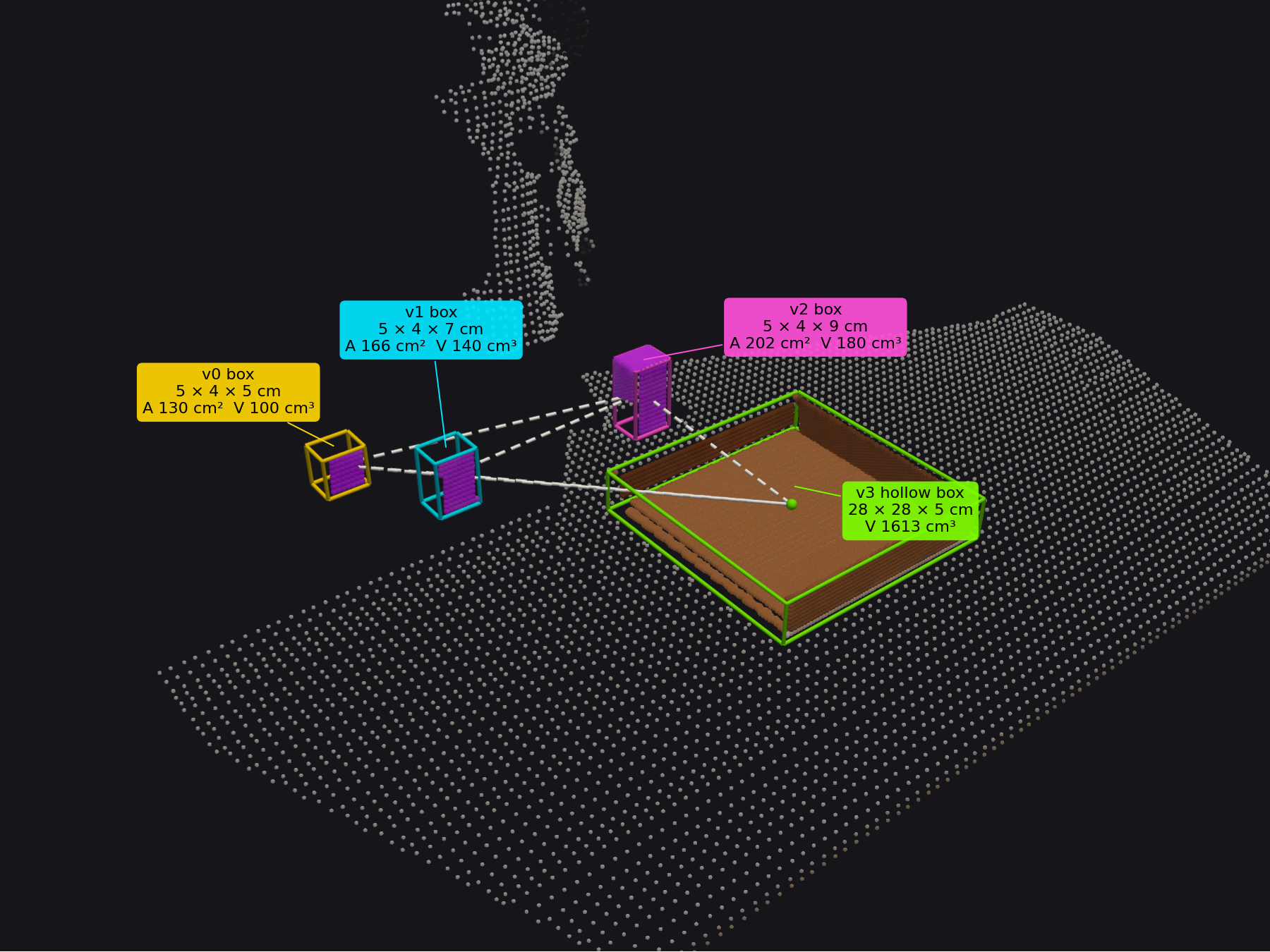}{
Place the 7, 5, and 9 cm tall objects into the basket in that order.
}
&
\qualDemo{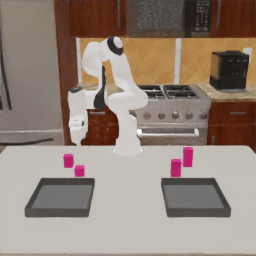}{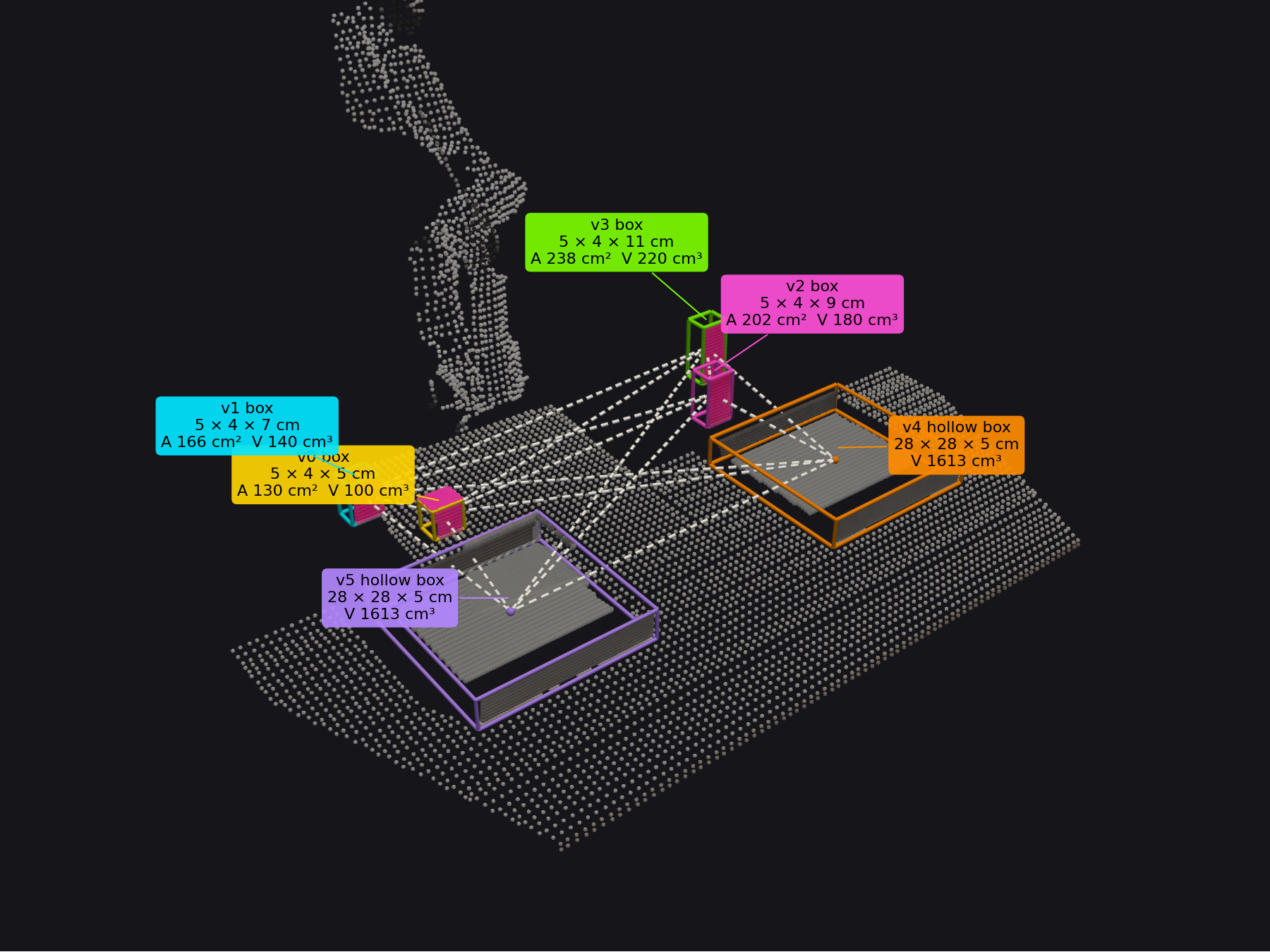}{
Sort objects by height: below 9 cm left, otherwise right.
}
\\
\midrule

\textbf{Constructive Planning}
&
\qualDemo{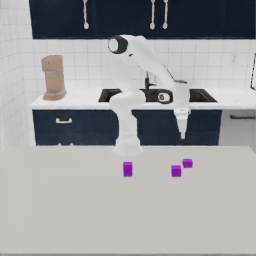}{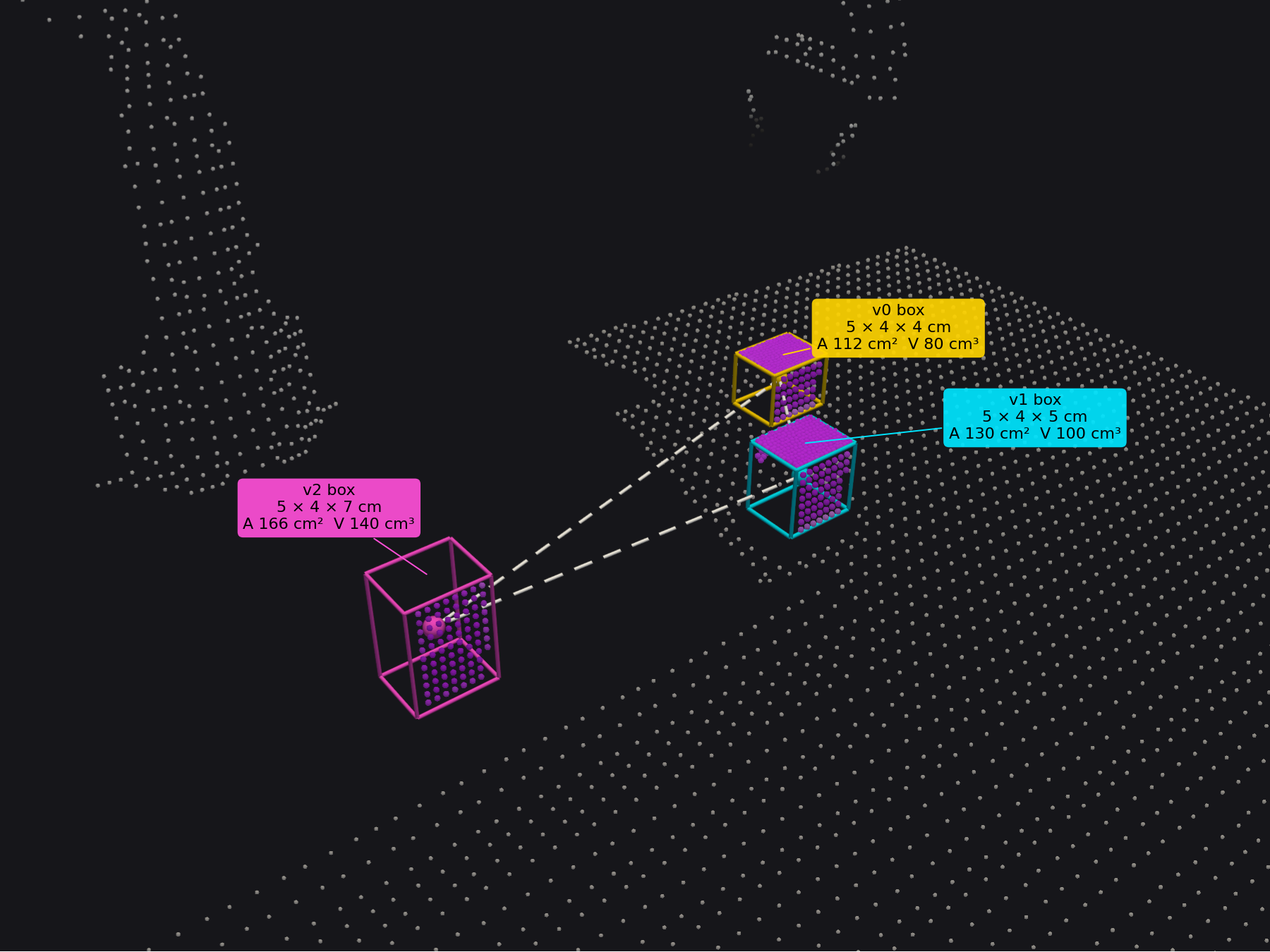}{
Build a 9 cm tall tower using at least two blocks.
}
&
\qualDemo{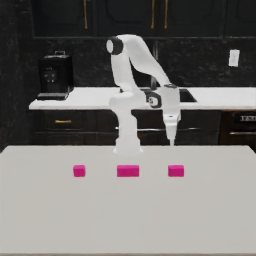}{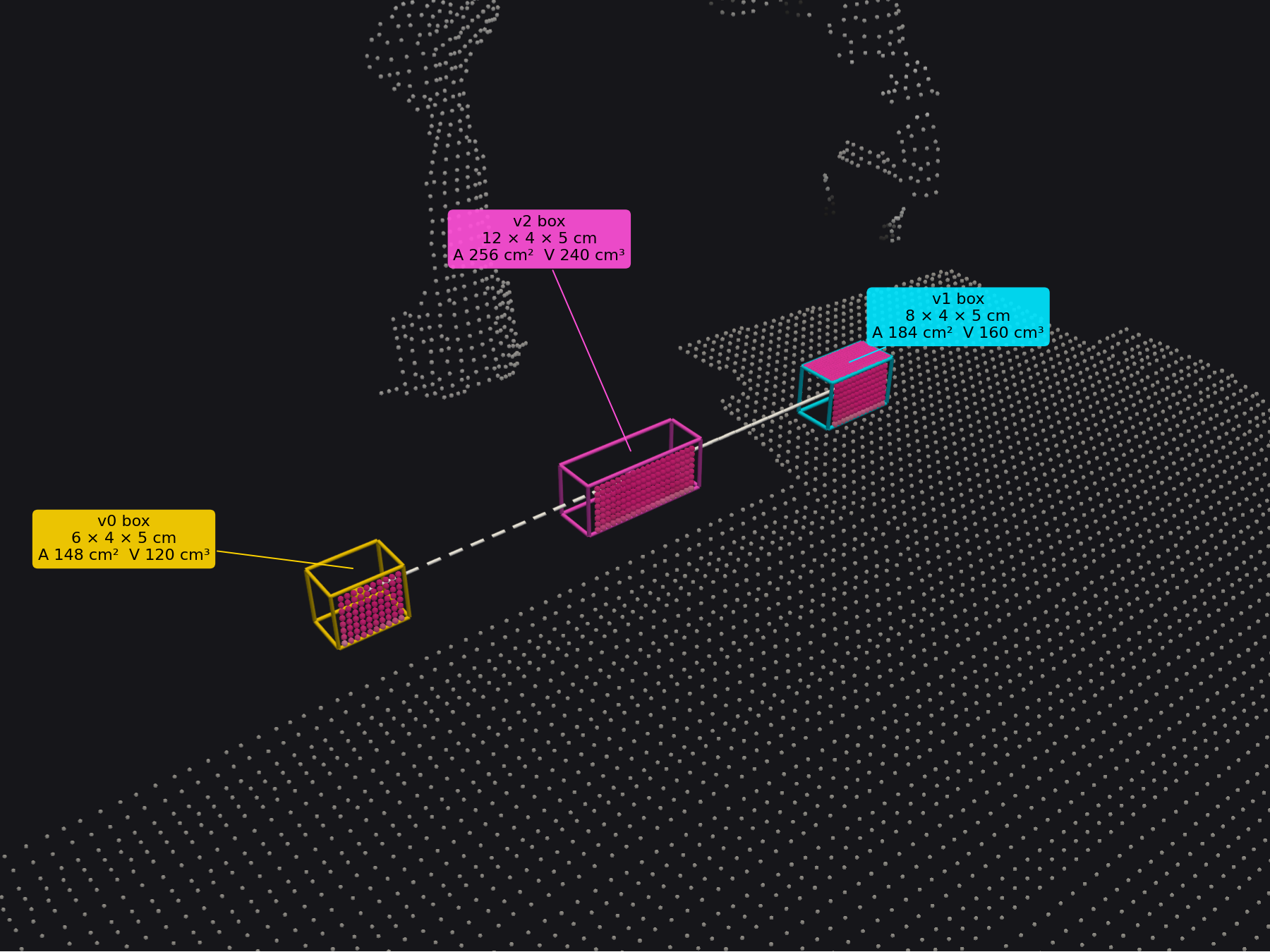}{
Build a 20 cm row using at least two blocks with touching end faces.
}
\\
\midrule

\textbf{Feedback-Driven Planning}
&
\qualDemo{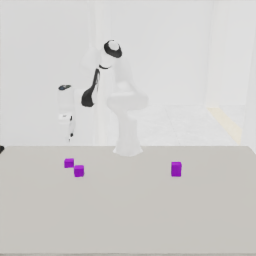}{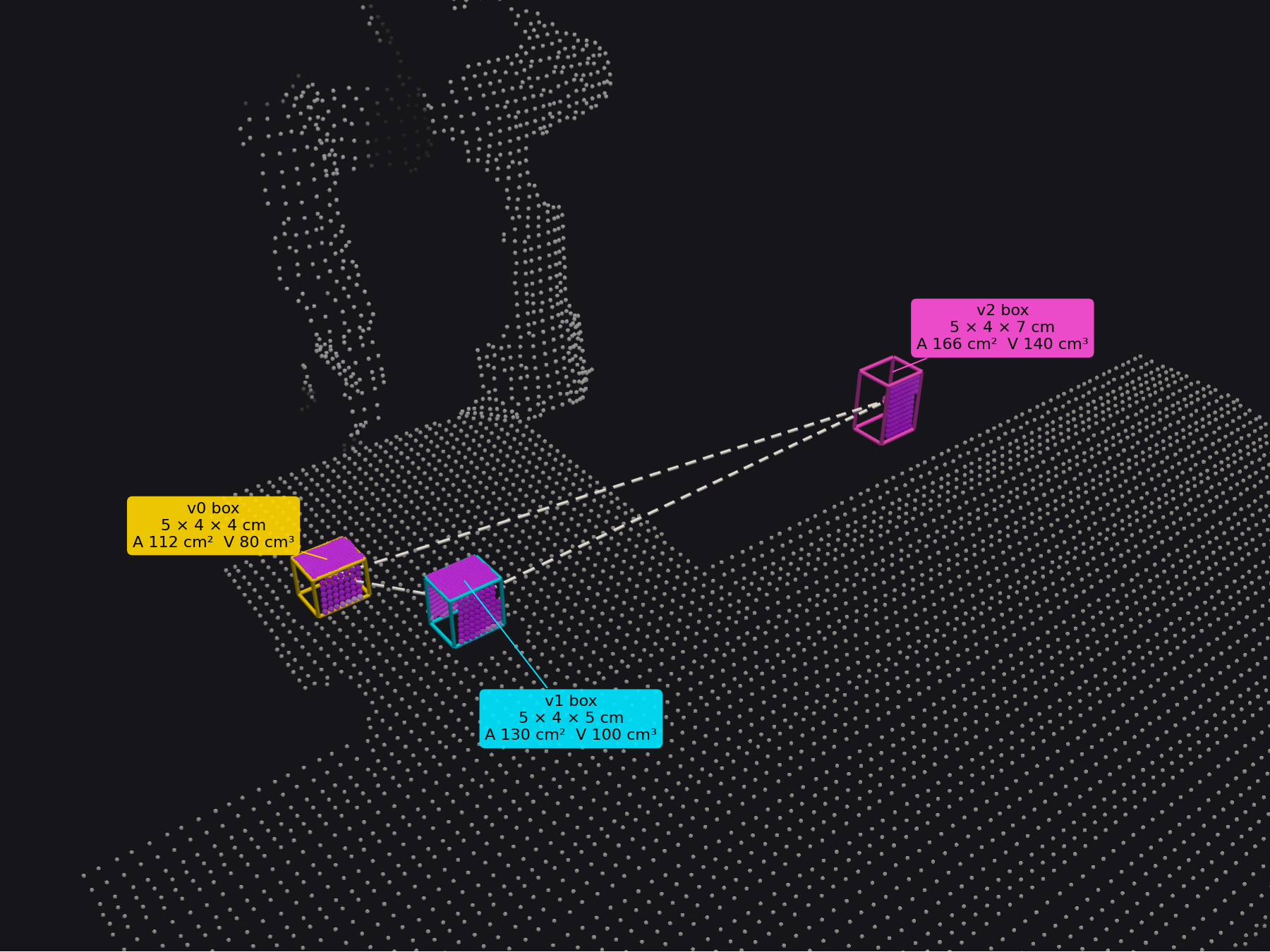}{
Stack blocks until the measured tower height reaches 9 cm.
}
&
\qualDemo{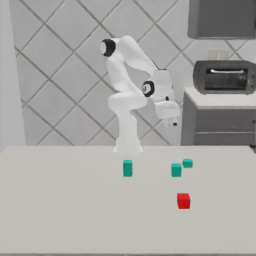}{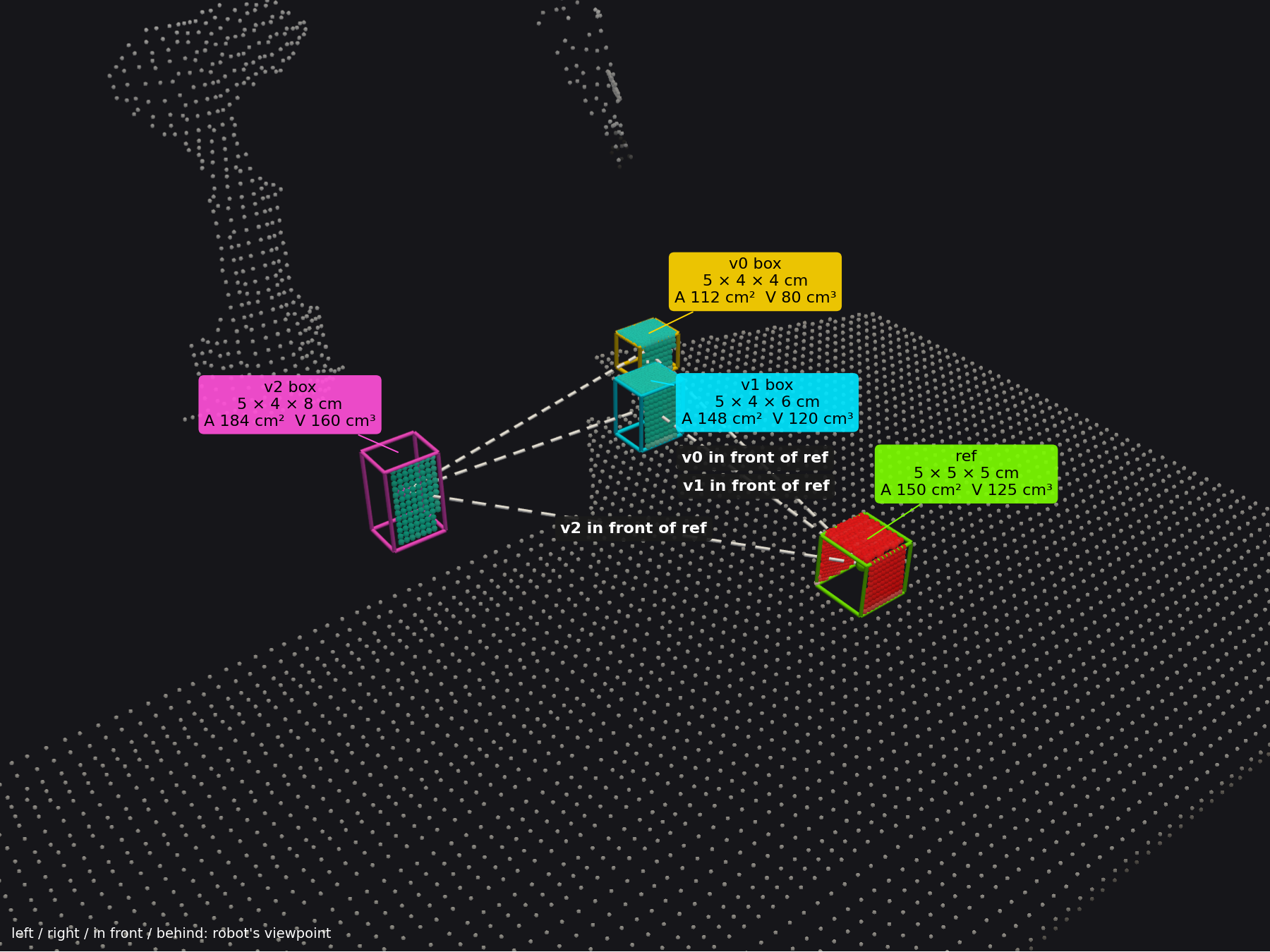}{
Place A 12 cm right of the reference, then B 10 cm right of A's achieved position.
}
\\

\bottomrule
\end{tabularx}
\end{table*}

\end{document}